\documentclass{article}
\usepackage{iclr2027_conference,times}

\usepackage{amsmath,amsfonts,bm}

\def\eqref#1{equation~\ref{#1}}

\def\1{\bm{1}}

\DeclareMathAlphabet{\mathsfit}{\encodingdefault}{\sfdefault}{m}{sl}
\SetMathAlphabet{\mathsfit}{bold}{\encodingdefault}{\sfdefault}{bx}{n}

\usepackage{hyperref}
\usepackage{url}
\usepackage{booktabs}
\usepackage{amssymb}
\usepackage{graphicx}
\usepackage{xcolor}
\usepackage{tikz}
\usepackage{placeins}

\newif\ifrevhighlight \revhighlightfalse
\newif\ifrevfinal     \revfinaltrue
\DeclareRobustCommand{\rev}[1]{\ifrevhighlight{\color{blue}#1}\else#1\fi}
\newcounter{pendingcount}\newcounter{branchcount}\newcounter{todocount}
\newcommand{\revfinalcheck}[1]{\ifrevfinal\PackageError{revision}{#1 left in a final build}{Fill or resolve it; see revision_numbers.tex}\fi}
\DeclareRobustCommand{\pending}[1]{\revfinalcheck{\string\pending}\stepcounter{pendingcount}\textcolor{red}{\textsf{[#1]}}}
\newcommand{\branchdep}[2]{\revfinalcheck{\string\branchdep}\stepcounter{branchcount}{\color{orange}#2}\textsuperscript{\textcolor{orange}{\textsf{#1}}}}
\DeclareRobustCommand{\authortodo}[1]{\revfinalcheck{\string\authortodo}\stepcounter{todocount}\textcolor{magenta}{\textsf{[AUTHOR: #1]}}}
\AtEndDocument{%
  \ifnum\value{pendingcount}>0 \PackageWarningNoLine{revision}{\arabic{pendingcount} pending placeholders remain}\fi
  \ifnum\value{branchcount}>0 \PackageWarningNoLine{revision}{\arabic{branchcount} branch-dependent passages remain}\fi
  \ifnum\value{todocount}>0 \PackageWarningNoLine{revision}{\arabic{todocount} author TODOs remain}\fi}

\newcommand{\gFarPairs}{48}
\newcommand{\gFar}{$+0.049$}
\newcommand{\gFarCI}{[0.033, 0.067]}
\newcommand{\gFarAssets}{6/6}
\newcommand{\gFarPairWins}{37}
\newcommand{\gFarP}{0.031 / 0.031}
\newcommand{\gFarBOne}{$+0.033$}
\newcommand{\gFarBOneCI}{[0.007, 0.059]}
\newcommand{\gFarBOneAssets}{5/6}
\newcommand{\gFarBFifteen}{$+0.066$}
\newcommand{\gFarBFifteenCI}{[0.053, 0.084]}
\newcommand{\farGBDT}{$-0.015$}
\newcommand{\farGBDTCI}{[$-0.027$, 0.001]}
\newcommand{\farGBDTAssets}{1/6}
\newcommand{\farLR}{$-0.018$}
\newcommand{\farLRCI}{[$-0.032$, $-0.0003$]}
\newcommand{\farLRAssets}{1/6}
\newcommand{\farGBDTverb}{does not differ significantly from}
\newcommand{\farLRverb}{is below}
\newcommand{\farCollapsedFrozen}{5}
\newcommand{\farCollapsedScratch}{4}
\newcommand{\farCollapsedFeat}{0}
\newcommand{\farFeatModels}{96}
\newcommand{\farFeatIdentical}{all 48}
\newcommand{\farFailedJobs}{264}
\newcommand{\seedOneRuns}{144}

\newcommand{\gSOneFifteen}{$+0.021$}
\newcommand{\gSOneFifteenCI}{[0.013, 0.030]}
\newcommand{\gSOneFifteenAssets}{6/6}
\newcommand{\gTwoSeedFifteen}{$+0.024$}
\newcommand{\gTwoSeedAll}{$+0.047$}
\newcommand{\ftFrozenSOne}{$+0.006$}
\newcommand{\ftFrozenSOneCI}{[$-0.001$, 0.015]}
\newcommand{\ftFrozenTwo}{$+0.006$}
\newcommand{\ftFrozenTwoAbs}{0.006}
\newcommand{\ftFrozenTwoCI}{[0.0004, 0.014]}
\newcommand{\ftFrozenTwoAssets}{5/6}
\newcommand{\ftHeldRuns}{48}
\newcommand{\ftHeldCollapsed}{1}
\newcommand{\ftHeldFrozen}{$+0.007$}
\newcommand{\ftHeldFrozenCI}{[0.00002, 0.015]}
\newcommand{\ftHeldFrozenAssets}{5/6}
\newcommand{\ftHeldGBDT}{$+0.007$}
\newcommand{\ftHeldGBDTCI}{[$-0.007$, 0.019]}
\newcommand{\ftHeldGBDTAssets}{4/6}
\newcommand{\ftHeldLR}{$+0.003$}
\newcommand{\ftHeldLRCI}{[$-0.009$, 0.015]}
\newcommand{\ftHeldLRAssets}{2/6}
\newcommand{\ftHeldScratch}{$+0.056$}
\newcommand{\ftHeldScratchCI}{[0.046, 0.067]}
\newcommand{\ftHeldScratchAssets}{6/6}
\newcommand{\computeGPUh}{1{,}646.9}
\newcommand{\computeJobs}{2{,}950}
\newcommand{\computeSeedGPUh}{111.6}
\newcommand{\computeFarGPUh}{186.8}
\newcommand{\computeHeldFtGPUh}{55.1}
\newcommand{\computeFarCPUJobs}{24}

\title{LOBRE: Transferable Limit Order Book Representations for Low-Data Regimes}

\author{Eljas Linna, Kestutis Baltakys, Juho Kanniainen}

\newcommand{\forestrow}[6]{%
  \draw[thick] (#3,#1) -- (#4,#1);
  \fill (#2,#1) circle[radius=1.6pt];
  \node[anchor=east] at (-0.053,#1) {#5};
  \node[anchor=west] at (0.077,#1) {#6};}

\iclrfinalcopy
\begin{document}

\maketitle

\begin{abstract}
\rev{%
Limit order book (LOB) forecasting models are often trained end to end for a single task, requiring substantial labeled data. We introduce \textsc{LOBRE}, a transformer encoder for irregular Nasdaq Level-3 message streams that represents each message as one token, and Aggregate Activity Forecasting (AAF), a label-free pretraining objective. AAF trains the pooled sequence representation used for frozen downstream adaptation to predict subsequent order-flow aggregates. We evaluate four short-horizon forecasting tasks with one and fifteen days of labels on six pretraining and six held-out assets. Our primary checkpoint combines AAF with BERT-style masked message modeling (MMM). With the encoder frozen and only a small task-specific head trained, LOBRE improves on the same transformer trained from scratch by a mean of 0.049 Macro-F1 across the twelve assets, with gains on every asset and the largest gain with one day of labels. It also matches gradient-boosted trees and logistic regression trained on 28 hand-crafted microstructure features, a level that no tuned end-to-end deep model in our study reaches. The advantage over training from scratch extends to six additional assets from other sectors, tested six months later (\gFar{} Macro-F1). The choice of pretraining objective is crucial: MMM alone leaves the pooled representation untrained, yielding a frozen encoder no better than training from scratch and below the feature models even after its readout is trained on target labels. Adding AAF with the same pretraining data and schedule raises mean Macro-F1 by 0.055, with gains on all six pretraining assets. Retraining both encoders' readouts preserves 0.039 of that gain, indicating that AAF changes the representation itself. An encoder pretrained with AAF alone performs at least as well and, when frozen, exceeds both feature models on all six pretraining assets.}
\end{abstract}

\section{Introduction}

\rev{Limit order books (LOBs) are the core trading mechanism of modern electronic financial markets. At its most granular level, market activity takes the form of an asynchronous message stream describing order submissions, cancellations, modifications and executions. These events arrive irregularly and interact through an evolving book state in non-stationary markets. A model trained for a particular security, period or forecasting target must therefore be adapted for a new asset, task or set of market conditions. Limited labeled data in the new setting can make this adaptation difficult.}

Most machine-learning approaches to LOB forecasting are designed for a specific supervised task. They commonly reconstruct fixed-depth book snapshots and train directly to predict future mid-price movements or related quantities \citep{tran2019tabl,zhang2019deeplob,passalis2021forecasting}. A complementary line of work models the underlying message stream autoregressively for order-flow generation and market simulation \citep{nagy2023generative,li2025mars}. Despite progress in both directions, models are typically optimized for a particular representation or objective. Extending them to new tasks or assets can require repeatedly learning similar market microstructure from task-specific data.

Message-level pretraining offers another possibility. Messages are the most granular observable components from which the LOB state emerges. Common structure could therefore be learned once from large unlabeled corpora and reused across forecasting problems, as in pretrained language models such as BERT \citep{devlin2019bert}. Recent work has established reusable representations of reconstructed LOB snapshots and generative foundation models of order flow \citep{li2026simlob,zhong2025lobench,li2025mars,zhang2026m3}. It remains less clear whether self-supervised pretraining directly on irregular Level-3 message streams can produce an encoder representation that supports such transfer\rev{, and which pretraining signal enables reuse when the encoder is frozen.}

\rev{We investigate this question with \textsc{LOBRE} (\emph{Limit Order Book Representation Encoder}), a transformer encoder with one complete market message per sequence position. It retains each message's event type, side, relative price, volume and inter-arrival time. We pair it with Aggregate Activity Forecasting (AAF), a label-free pretraining objective that addresses a limitation of BERT-style masked message modeling (MMM). MMM trains the per-message states but provides no supervision to the pooled representation used by downstream heads. AAF trains this representation to forecast aggregate future order flow. Our primary checkpoint combines AAF with MMM, while an AAF-only control shows no measurable benefit from adding MMM to AAF.}

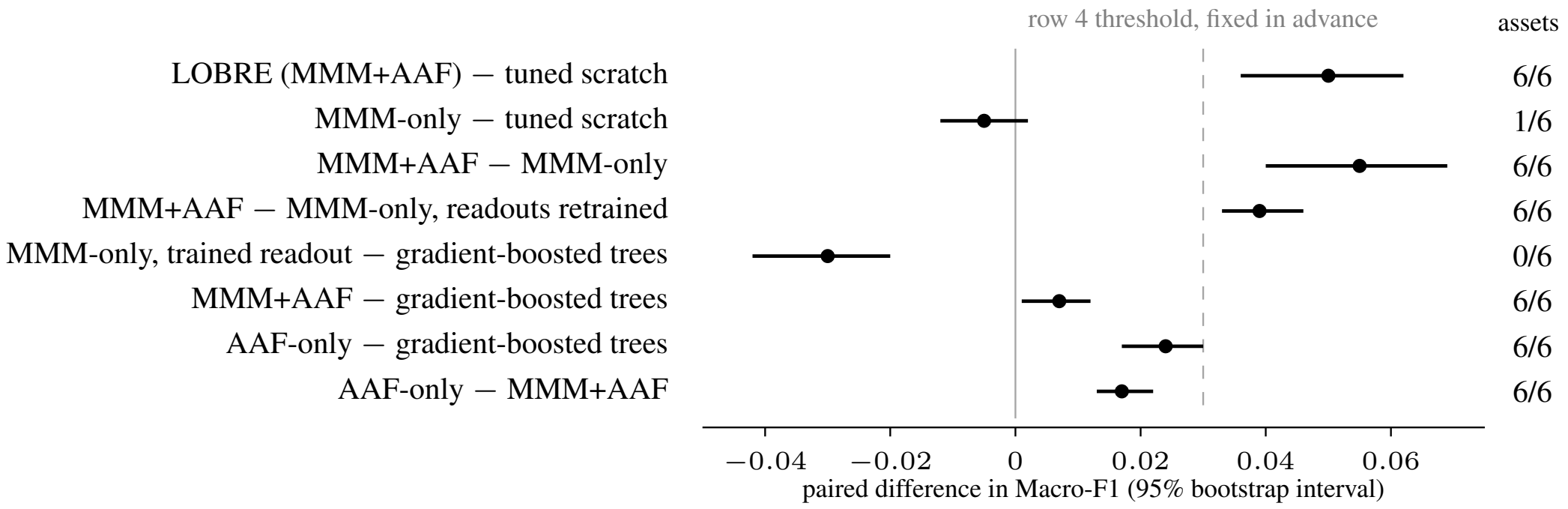
\begin{figure}[t]
\centering
\resizebox{\textwidth}{!}{%
\begin{tikzpicture}[x=50cm,y=-0.36cm,font=\scriptsize]
  \draw[gray!70] (0,0.4) -- (0,8.6);
  \draw[gray!70,dashed] (0.03,0.4) -- (0.03,8.6);
  \node[gray,anchor=south,font=\tiny] at (0.03,0.35) {row 4 threshold, fixed in advance};
  \node[anchor=south,font=\tiny] at (0.082,0.35) {assets};
  \draw (-0.05,8.8) -- (0.075,8.8);
  \foreach \t/\l in {-0.04/$-0.04$,-0.02/$-0.02$,0/$0$,0.02/$0.02$,0.04/$0.04$,0.06/$0.06$}{%
    \draw (\t,8.8) -- (\t,9.0) node[below,font=\tiny]{\l};}
  \node[font=\tiny] at (0.0125,10.2) {paired difference in Macro-F1 (95\% bootstrap interval)};
  \forestrow{1}{0.050}{0.036}{0.062}{LOBRE (MMM+AAF) $-$ tuned scratch}{6/6}
  \forestrow{2}{-0.005}{-0.012}{0.002}{MMM-only $-$ tuned scratch}{1/6}
  \forestrow{3}{0.055}{0.040}{0.069}{MMM+AAF $-$ MMM-only}{6/6}
  \forestrow{4}{0.039}{0.033}{0.046}{MMM+AAF $-$ MMM-only, readouts retrained}{6/6}
  \forestrow{5}{-0.030}{-0.042}{-0.020}{MMM-only, trained readout $-$ gradient-boosted trees}{0/6}
  \forestrow{6}{0.007}{0.001}{0.012}{MMM+AAF $-$ gradient-boosted trees}{6/6}
  \forestrow{7}{0.024}{0.017}{0.030}{AAF-only $-$ gradient-boosted trees}{6/6}
  \forestrow{8}{0.017}{0.013}{0.022}{AAF-only $-$ MMM+AAF}{6/6}
\end{tikzpicture}}
\caption{\rev{Contribution of the pretraining objective and readout to frozen-encoder performance. Paired Macro-F1 differences on the six main assets (48 cells), with all pretrained encoder bodies frozen. MMM+AAF denotes the primary checkpoint. Bars show 95\% bootstrap intervals over assets and test days; counts on the right give the number of assets (out of six) favouring the first model in each comparison. The dashed line marks the $+0.030$ threshold fixed in advance for row 4 (Section~\ref{subsec:aaf-ablation}). Per-cell values are reported in Appendix~\ref{app:full-results}.}}
\label{fig:attribution}
\end{figure}

\rev{We study four forecasting tasks with target-asset budgets of one to fifteen trading days, including six assets excluded from pretraining and a test period with higher message rates and volatility than the training period. For frozen reuse, the choice of pretraining objective matters more than pretraining alone (Figure~\ref{fig:attribution}). An encoder pretrained with MMM alone performs no better when frozen than the same model trained from scratch, and remains below models using hand-crafted microstructure features even after its readout is trained on target labels. Adding AAF with identical pretraining data and schedule brings performance to the level of these feature models, largely through changes to the token representation rather than the readout alone. Pretraining with AAF alone performs at least as well. For the representational ablation, we fixed the decision rule before examining its MMM+AAF results (Appendix~\ref{app:checkpoints}).}

Our main contributions are:
\rev{%
\begin{itemize}
\item \textbf{The role of the pretraining objective in frozen reuse.} In ablations matched for pretraining data and schedule, an encoder pretrained with MMM alone performs no better when frozen than training from scratch and remains below the feature models even with a readout trained on target labels. Adding AAF raises Macro-F1 by 0.055, of which 0.039 remains after both readouts are retrained, indicating a change in the token representation itself. AAF alone performs at least as well and, when frozen, exceeds both feature models on all six pretraining assets.
\item \textbf{AAF and \textsc{LOBRE}.} AAF directly supervises the pooled representation used by downstream heads through label-free forecasting of aggregate future order flow. LOBRE encodes irregular Level-3 streams with one complete message per position and continuous-time rotary embeddings.
\item \textbf{Consistent gains under a controlled comparison.} With each comparator's learning rate selected separately, frozen LOBRE improves on scratch training by a mean of 0.049 Macro-F1 across the twelve assets, with gains on every asset, and the advantage extends to six additional assets from other sectors. It matches the feature models on pretraining and held-out assets. On the pretraining assets, every tuned end-to-end deep model performs below the feature models, whereas fine-tuned LOBRE exceeds them. We report asset-level tests, bootstrap intervals and a second downstream seed, and re-score the submitted runs.
\end{itemize}}

\section{Related Work}
\label{sec:related-work}

\paragraph{Task-specific LOB forecasting.}
Supervised LOB models such as TABL, DeepLOB, HLOB, LiT and TLOB \citep{tran2019tabl,zhang2019deeplob,briola2025hlob,xiao2025lit,berti2025tlob} learn representations from reconstructed book states while optimizing a task-specific objective. \citet{sirignano2019universal} provided large-scale evidence of structure shared across securities.

\paragraph{LOB representation and message-level models.}
SimLOB learns compact representations of reconstructed LOB sequences with a transformer autoencoder \citep{li2026simlob}. LOBench benchmarks transferable LOB representations, including adaptation of a frozen pretrained encoder with lightweight downstream models \citep{zhong2025lobench}. \rev{Both operate on reconstructed book states, whereas LOBRE operates on the message stream and supervises its pooled representation with a forecasting target.} Message-level generative models tokenize order flow for autoregressive generation and market simulation \citep{nagy2023generative,li2025mars,zhang2026m3,nagy2025lobbench}. \rev{These models are trained to generate future messages; LOBRE instead uses a bidirectional encoder whose pooled representation serves as the input to lightweight forecasting heads.}

\paragraph{Transferable time-series pretraining.}
Pretrained time-series models such as MOMENT, TimesFM and Moirai, along with the financial model Kronos, transfer across datasets and tasks \citep{goswami2024moment,das2024timesfm,woo2024moirai,shi2025kronos}. TimeSiam learns temporal relations between separated subseries rather than relying only on within-window reconstruction \citep{dong2024timesiam}. \rev{AAF follows a similar principle by supervising the pooled representation with aggregate future activity. In LOBRE, masked reconstruction alone leaves the pooler untrained, and we show that frozen adaptation through this pooler performs no better than training from scratch.}

\section{LOBRE}
\label{sec:lobre}

LOBRE is a bidirectional transformer encoder that preserves event-stream granularity. Each complete market message occupies one sequence position. The pretrained base is reused across tasks through lightweight heads.

\subsection{Message representation}
\label{subsec:representation}

Preprocessing starts from the standard LOBSTER representation~\citep{huang2011lobster}, which expresses market activity as self-contained messages $\mathbf{m}_i=(a_i,d_i,p_i,v_i,t_i)$. Here, $a_i$ denotes the activity or event type, $d_i$ the order direction, $p_i$ the absolute price, $v_i$ the volume, and $t_i$ the exchange timestamp.

LOBRE transforms each raw message into a hybrid discrete--continuous representation. The absolute price $p_i$ is first expressed as a relative price difference $\delta p_i$ measured in ticks from the same-side best price. Event type, direction, and quantized price and volume information are then combined into a categorical message token $c_i$. \rev{A frequency-based vocabulary retains the 665 message combinations with an occurrence rate above $0.01\%$ (Appendix~\ref{sec:pre-processing-details}).} Combinations below this limit are replaced by a generic \textsc{Unknown} token. A \textsc{Mask} token is reserved for pretraining (Section~\ref{subsec:pretraining}). The final vocabulary is $\mathcal{V}=\{1,\ldots,667\}$, $c_i\in\mathcal{V}$.

Quantization provides a compact description of each message but would discard potentially relevant numerical precision if used alone. We therefore retain continuous representations of relative price and volume in parallel. The relative price $\delta p_i$ and volume $v_i$ are transformed into scaled values $\tilde p_i,\tilde v_i\in[0,1]$ using methods described in Appendix~\ref{sec:pre-processing-details}. Absolute timestamps are replaced by the inter-arrival time
\(\Delta t_i=t_i-t_{i-1}\), which is similarly mapped to a scaled value $\widetilde{\Delta t}_i\in[0,1]$.

Message $i$ is thus represented by $\mathbf{x}_i=(c_i,\tilde p_i,\tilde v_i,\widetilde{\Delta t}_i)\in\mathcal{V}\times[0,1]^3$, with one sequence position per market message. An input window of size $L$ is $\mathbf{X}=(\mathbf{x}_1,\ldots,\mathbf{x}_L)$.

\subsection{Encoder and sequence pooling}
\label{subsec:encoder}

The input representations pass through a standard stack of transformer encoder layers with bidirectional self-attention. To account for irregular message arrival, we extend rotary positional embeddings (RoPE)~\citep{su2024roformer} to continuous time, following~\cite{li2025mira} but using scaled cumulative time. For message position $i$, the RoPE rotation uses the sum of the clipped and scaled inter-arrival times, $T_i = \sum_{j=1}^{i} \widetilde{\Delta t}_j$, rather than the integer sequence index. The clipped and scaled inter-arrival time $\widetilde{\Delta t}_j$ is defined in Appendix~\ref{sec:pre-processing-details}.

In addition to contextual representations for individual messages, LOBRE learns a single representation of the complete input window. A learned attention pooler assigns weights to the contextualized message states and returns their weighted sum,
\begin{equation}
    \mathbf{z}
    = \sum_{i=1}^{L} \alpha_i \mathbf{h}_i,
    \qquad
    \sum_{i=1}^{L}\alpha_i=1 ,
\end{equation}
where $\mathbf{h}_i$ is the contextual representation of message $i$\rev{, formed by a learned weighted mix of the encoder layers' outputs (the \emph{layer mix}, Appendix~\ref{sec:model-details})}. The pooler belongs to the pretrained base rather than a downstream head, so the pooled representation transfers with the encoder.

\subsection{Self-supervised pretraining}
\label{subsec:pretraining}

\rev{The primary LOBRE checkpoint is pretrained with two self-supervised objectives.} First, \emph{Masked Message Modeling} (MMM) randomly hides or scrambles complete messages, analogous to masked language modeling in BERT~\citep{devlin2019bert}. This encourages the per-message hidden states to capture local and contextual structure in the observed order flow. \rev{MMM does not use the pooled representation $\mathbf{z}$, so the attention pooler and layer mix receive no gradient and retain their initial values. When this base is frozen, the downstream head therefore receives a representation formed by an untrained readout (Section~\ref{subsec:aaf-ablation}).} We add a second objective, Aggregate Activity Forecasting (AAF), to forecast aggregate market activity at multiple message offsets beyond the sequence.

For an input sequence of length $L$, MMM predicts at every message position $i\in\{1,\ldots,L\}$. It outputs a categorical distribution $\hat{\mathbf{p}}_i\in\mathbb{R}^{667}$ over the $667$ message tokens and three continuous predictions $(\hat{p}_i,\hat{v}_i,\hat{t}_i)\in[0,1]^3$ for the scaled price difference, volume, and inter-message time, respectively. The MMM loss is evaluated only at the masked positions $\mathcal{M}$, against their original uncorrupted values.

In parallel, AAF uses the pooled sequence representation to predict market activity beyond the input window. For $O$ predefined message offsets and $F$ forecast features, its output is $\hat{\mathbf{Y}}_{\mathrm{forecast}}\in[-1,1]^{O\times F}$. Each row corresponds to one future offset and contains scaled targets for aggregate bid- and ask-side volume changes across book-depth regions, best bid and ask price movements, elapsed time since the input sequence ended, and the number of executions.

\rev{MMM supervises the per-position contextual representations, whereas AAF also trains the pooled representation $\mathbf{z}$ used by downstream heads. AAF's forecasting objective changes the per-position representations as well (Section~\ref{subsec:aaf-results}).} Forecast errors are minimized using a robust regression loss. The overall pretraining objective is $\mathcal{L}_{\mathrm{pre}}=\mathcal{L}_{\mathrm{MMM}}+\mathcal{L}_{\mathrm{AAF}}$, where $\mathcal{L}_{\mathrm{AAF}}$ includes the weight $\lambda_{\mathrm{f}}$, which controls the contribution of the prospective forecasting task. Appendix~\ref{sec:training-details} gives the exact masking, normalization, target construction, and loss settings.

\subsection{Downstream adaptation}
\label{subsec:adaptation}

After pretraining, the message embeddings, transformer encoder, and sequence pooler form the transferable LOBRE base. To introduce a downstream task, we attach a small prediction head to the pooled representation $\mathbf{z}$. For classification, we use a compact residual feed-forward block followed by a task-specific output layer. Appendix~\ref{sec:model-details} gives the full architecture.

We can freeze the base and train only the head, or fine-tune both. Frozen adaptation is the intended use: a single pretrained representation can serve several forecasting tasks without requiring a separate encoder for each task.

\section{Experimental Design}
\label{sec:experimental}

\rev{We study label scarcity using target-asset budgets of one to fifteen consecutive trading days, and assess transfer to assets excluded from pretraining and to a later test period. Budget days are selected chronologically, without reference to market conditions. For all twelve assets, the median test window has a higher message rate and volatility than the median window from the last fifteen training days (message rates are 1.03 to 2.47 times higher; Appendix~\ref{app:conditions}). Because defining market regimes requires specialized and often proprietary trading knowledge, we study data scarcity by restricting the number of labeled asset--days rather than defining specific regimes. Section~\ref{sec:discussion} examines whether the advantage depends on typical market conditions.}

\rev{The experiments address five questions: (1)~How does a frozen pretrained message encoder compare with tuned end-to-end models and with models using hand-crafted microstructure features (Section~\ref{subsec:benchmark-results})? (2)~Which pretraining objective enables effective frozen adaptation (Section~\ref{subsec:aaf-results})? (3)~How much does pretraining gain over training from scratch as the label budget varies (Section~\ref{subsec:low-data})? (4)~Does this gain transfer to assets excluded from pretraining and to a later test period (Section~\ref{subsec:held-out})? (5)~How much does fine-tuning add over a frozen base (Section~\ref{subsec:frozen})? The principal comparisons hold downstream data fixed while varying initialization, pretraining objective and adaptation strategy.}

\subsection{Data}
\label{subsec:data}

We use Nasdaq Level-3 message data covering 12 assets over 94 trading days
from 2025-10-01 to 2026-02-13, comprising approximately 2.0 billion messages.
The assets are divided into six \emph{main} assets used for self-supervised
pretraining and six disjoint \emph{held-out} assets used to evaluate
cross-asset transfer: $\mathcal{A}_{\mathrm{main}}=\{$AAPL, AMD, AMZN, ASML, GOOG, PLTR$\}$ and $\mathcal{A}_{\mathrm{held}}=\{$MSFT, META, INTC, NFLX, NVDA, TSLA$\}$.
\rev{To assess transfer across sectors and time, we evaluate six additional assets, termed \emph{far} assets: $\mathcal{A}_{\mathrm{far}}=\{$COP, MRK, MRNA, NEM, PG, SCHW$\}$. These represent energy, pharmaceuticals, biotechnology, mining, consumer staples and financials, respectively. We apply the same budget rules and evaluate them about six months later, from 2026-08-03 to 2026-08-14 (Appendix~\ref{app:far}).}

Trading days are partitioned chronologically into training
($\mathcal{T}_{\mathrm{train}}$: 2025-10-01--2026-01-16), validation
($\mathcal{T}_{\mathrm{val}}$: 2026-01-20--2026-01-30), and test
($\mathcal{T}_{\mathrm{test}}$: 2026-02-02--2026-02-13) periods. LOBRE is
pretrained using only
$\mathcal{A}_{\mathrm{main}}\times\mathcal{T}_{\mathrm{train}}$, with
$\mathcal{A}_{\mathrm{main}}\times\mathcal{T}_{\mathrm{val}}$ used for
pretraining validation. \rev{Thus, no message from an asset in $\mathcal{A}_{\mathrm{held}}\cup\mathcal{A}_{\mathrm{far}}$ is used in pretraining, and $\mathcal{T}_{\mathrm{test}}$ is reserved for final evaluation. The categorical token vocabulary is fixed before model training from unlabeled message statistics (Appendix~\ref{sec:pre-processing-details}).}

Downstream adaptation is performed separately for each target asset
$a\in\mathcal{A}_{\mathrm{main}}\cup\mathcal{A}_{\mathrm{held}}\cup\mathcal{A}_{\mathrm{far}}$ under
\rev{training budgets $B\in\{1,15\}$ asset--days in all revised comparisons. The feature baselines also cover $B\in\{3,8\}$. Appendix~\ref{app:submitted} reports runs from the submitted protocol at $B\in\{3,8\}$.} For budget $B$, the training
set consists of the $B$ most recent days of $\mathcal{T}_{\mathrm{train}}$ for
asset $a$, making the budgets nested. Validation uses the first
$V(B)=\lceil0.2B\rceil$ days of $\mathcal{T}_{\mathrm{val}}$ for the same
asset, while evaluation always uses all available observations for $a$ in
$\mathcal{T}_{\mathrm{test}}$. \rev{A separate head is trained for each combination of task, asset and budget.}

\subsection{Downstream tasks}
\label{subsec:downstream-tasks}

We evaluate transfer across downstream forecasting tasks $\mathcal{Q}=\{\tau_1,\ldots,\tau_K\}$. Each task $\tau\in\mathcal{Q}$ in Table~\ref{tab:downstream-tasks} defines a target $y^\tau$ from market activity strictly after the input window. All tasks use the classification head of Section~\ref{subsec:adaptation} (definitions in Appendix~\ref{sec:downstream-tasks-details}). \rev{Pretraining uses no downstream labels, although AAF targets and task labels are computed from the same future order flow. Table~\ref{tab:downstream-tasks} identifies the AAF target most closely related to each task label and characterizes their overlap. Section~\ref{sec:discussion} examines whether AAF's advantage varies with this overlap.}

\begin{table}[t]
\caption{Downstream tasks \rev{and the AAF pretraining target closest to each label.}}
\label{tab:downstream-tasks}
\centering\small\setlength{\tabcolsep}{4pt}
\begin{tabular}{lp{2.1cm}lp{2.1cm}p{3.2cm}l}
\toprule
\textbf{Task} & \textbf{Target} & \textbf{Horizon} & \textbf{Classes} & \textbf{Closest AAF target} & \textbf{Overlap}\\
\midrule
$\tau_{\mathrm{midprice}}$ & Next mid-price move direction & Until next move & 2 (down, up) & Best bid/ask change at $\le$100 messages & Medium--low\\
$\tau_{\mathrm{cross}}$ & Spread-crossing direction & 500 steps & 3 (down, no crossing, up) & Best bid/ask change at 25/50/100 & Medium\\
$\tau_{\mathrm{ofi}}$ & Order-flow imbalance & 100 steps & 3 (bid-side, neutral, ask-side) & Signed net volume per side and depth, 25/50/100 & High\\
$\tau_{\mathrm{freq}}$ & Message frequency change & 100 steps & 3 (faster, no change, slower) & Elapsed time to offset 100 & High\\
\bottomrule
\end{tabular}
\end{table}

\subsection{Model variants and baselines}
\label{subsec:baselines}

We evaluate three LOBRE variants. \emph{Frozen} initializes the base from the MMM+AAF checkpoint and keeps it fixed. Only the task-specific prediction head \rev{(0.13M parameters)} is trained, allowing the base to be reused across tasks. \rev{\emph{Fine-tuned} uses the same initialization but updates both the base and the head, with a smaller learning rate for the base.} \emph{\rev{Scratch}} \rev{(random initialization)} trains an architecturally identical LOBRE and the same downstream head from scratch on the target data. \rev{A \emph{frozen random encoder}, paired with the same head trained at the same learning rate as in frozen LOBRE, separates the contribution of pretrained weights from that of head-only optimization. Each variant's learning rate is selected separately on validation loss (Section~\ref{subsec:evaluation} and Appendix~\ref{app:protocol}).} The variants share the architecture, inputs, labels and target-data budget.

\rev{Our pretrained-representation baseline is the same encoder pretrained with BERT-style masked message modeling using identical pretraining data and schedule (MMM-only, Section~\ref{subsec:aaf-ablation}). This baseline tests whether masked-message pretraining alone is sufficient for frozen adaptation. For external comparison, we train TABL \citep{tran2019tabl} and DeepLOB \citep{zhang2019deeplob} on the same tasks and data, each with its own selected learning rate. DeepLOB uses per-window input normalization and its original input length of 100 snapshots (Appendix~\ref{app:model-details-baselines}). As feature-based references, we fit gradient-boosted trees and logistic regression on 28 hand-crafted microstructure features from the same 512-message input windows. These include spread and mid-price changes, depth imbalance, the best-quote order-flow imbalance of \citet{cont2014priceimpact}, log depth, and inter-message time, volume and price-difference statistics. We select their hyperparameters by validation log loss. Their test windows are identical to those used by the neural models (Appendix~\ref{app:model-details-baselines}).}

\subsection{Pretraining objective controls}
\label{subsec:aaf-ablation}

\rev{Our primary checkpoint is the submitted MMM+AAF checkpoint, unchanged throughout this revision. It was selected by pretraining validation loss, before any downstream evaluation. Unless another objective is specified, references to LOBRE and its frozen and fine-tuned variants denote this checkpoint, which is used in all transfer and adaptation comparisons. The MMM-only and AAF-only controls below are evaluated frozen on the main assets. They use the same pretraining data ($\mathcal{A}_{\mathrm{main}}\times\mathcal{T}_{\mathrm{train}}$), optimizer, learning-rate schedule and number of epochs as the primary checkpoint.
(i)~\emph{MMM-only} omits $\mathcal{L}_{\mathrm{AAF}}$. It replaces the submitted MMM-only checkpoint, whose schedule was not matched (Appendix~\ref{app:checkpoints}).
(ii)~\emph{AAF-only} omits $\mathcal{L}_{\mathrm{MMM}}$.
(iii)~To separate changes in the encoder body from changes in the readout, we re-initialize the attention pooler and layer mix (together, the \emph{readout}) of both the MMM-only and MMM+AAF encoders to uniform mean pooling. MMM leaves this readout untrained during pretraining (Section~\ref{subsec:pretraining}). We then train both readouts and their task heads on target labels while keeping the encoder bodies frozen, so the two models differ only in the pretrained encoder body. Before collecting or examining any MMM+AAF results from this control, we fixed a criterion for concluding that AAF shapes the representation itself: a difference of at least 0.030 Macro-F1, a 95\% bootstrap interval above zero and positive differences on at least five of six assets.}

\subsection{Evaluation protocol}
\label{subsec:evaluation}
We evaluate each task using Macro-F1 ($M_\tau=\mathrm{MacroF1}$) and assess data efficiency by comparing scores at different target-data budgets. Where relevant, we report performance separately by target-data budget and security split rather than averaging across tasks with different output spaces or metrics. The principal comparisons pair model variants trained and evaluated on the same target-data windows and test observations.

Adjacent LOB messages are strongly dependent. We therefore sample input sequences $\mathbf{X}$ with a stride equal to the sequence length $L=512$ messages, avoiding overlap between observations. We use the same stride for training, validation, and test data.

\rev{\paragraph{Training protocol.} All downstream neural models use 200 warmup steps followed by cosine decay to one tenth of the peak learning rate. Training runs for at least 3,000 optimizer steps and otherwise up to 50 epochs, with early-stopping patience of 10 epochs and a 3-hour cap. We select each model's peak learning rate by validation loss on three sweep assets and two tasks, never by test scores (Appendix~\ref{app:protocol}). Re-scoring the submitted runs, which shared a single untuned schedule, gives a frozen-encoder score close to that of the revised run (0.445 submitted, 0.446 re-run). The comparators, however, were undertuned: DeepLOB predicted a single class in 19 of 48 submitted runs, compared with 4 of 48 after tuning (Appendix~\ref{app:submitted}).}

\rev{\paragraph{Statistics.} We report the mean paired difference across combinations of task, budget and asset, together with the number of assets (out of six) favouring the first model in each comparison. We use two-sided sign and Wilcoxon tests over assets (smallest attainable $p$: 0.031) and a 95\% bootstrap interval from 2,000 resamples over assets and test days. These tests and intervals account for dependence arising from shared encoders and test days; win counts across cells are therefore not independent. Results use one downstream training seed unless otherwise stated (Appendix~\ref{app:seeds-runs}).}

\section{Results}
\label{sec:results}

\rev{Table~\ref{tab:app-paired} (Appendix~\ref{app:full-results}) lists every paired comparison supporting the claims below, with intervals, asset wins and tests.}

\subsection{Comparing deep models, feature models and pretrained encoders}
\label{subsec:benchmark-results}

\rev{The main-asset results fall into two performance groups (Table~\ref{tab:results}). Tuned end-to-end deep models (the scratch transformer, DeepLOB and TABL) and the MMM-only encoder, with or without a trained readout, achieve mean Macro-F1 scores of 0.387--0.409. Each performs below gradient-boosted trees on all six assets. The feature models (0.438, 0.442) and frozen LOBRE (0.446) form the higher-performing group. Frozen LOBRE exceeds gradient-boosted trees by $+0.007$ (CI [0.001, 0.012], 6/6 assets) and performs comparably to logistic regression ($+0.004$, CI [$-0.002$, 0.009]). Fine-tuned LOBRE exceeds both feature models, by $+0.014$ and $+0.010$, respectively (CIs [0.007, 0.020] and [0.004, 0.017]). Excluding the italicized ablation row, a pretrained LOBRE variant achieves the highest or joint-highest mean in seven of eight task--budget cells. Logistic regression leads on OFI at $B=1$ (0.363, compared with 0.345 for frozen LOBRE), using features that include a close analogue of the OFI label. Frozen LOBRE also exceeds tuned DeepLOB and TABL by 0.055 and 0.059, respectively (6/6 assets each). These comparisons establish relative performance and Sections~\ref{subsec:aaf-results}--\ref{subsec:low-data} isolate the contribution of pretraining.}

\rev{The AAF-only ablation (italicized row) achieves a mean Macro-F1 of 0.463, exceeding gradient-boosted trees by 0.024 and logistic regression by 0.021 (6/6 assets each). Its score is highest in five of eight cells (underlined), although it remains below both feature models on OFI at $B=1$.}

\begin{table}[t]
\caption{\rev{Mean Macro-F1 across the six main assets, reported as $B=1$ / $B=15$, with one downstream seed and ten test days. LOBRE denotes the primary MMM+AAF checkpoint; Uniform gives the Macro-F1 of uniform random guessing on the test labels; GBDT denotes gradient-boosted trees. The final column averages all 48 runs. Bold marks the best score per cell excluding the italicized objective ablation; underlining marks the best score including it. Paired statistics are reported in Section~\ref{sec:results} and Appendix~\ref{app:full-results}.}}
\label{tab:results}
\centering\small\setlength{\tabcolsep}{3pt}
\begin{tabular}{lccccc}
\toprule
Arm & Msg.\ freq. & Mid-price & OFI & Spread cross. & Mean\\
\midrule
Uniform guess & 0.327 & 0.500 & 0.319 & 0.307 & --\\
Frozen random encoder & 0.345 / 0.358 & 0.452 / 0.506 & 0.314 / 0.341 & 0.325 / 0.321 & 0.370\\
TABL (tuned) & 0.323 / 0.368 & 0.501 / 0.595 & 0.321 / 0.311 & 0.326 / 0.348 & 0.387\\
DeepLOB (tuned) & 0.318 / 0.353 & 0.490 / 0.603 & 0.337 / 0.351 & 0.319 / 0.350 & 0.390\\
MMM-only, frozen & 0.373 / 0.412 & 0.480 / 0.518 & 0.298 / 0.347 & 0.338 / 0.358 & 0.390\\
LOBRE, scratch (tuned) & 0.340 / 0.437 & 0.454 / 0.625 & 0.299 / 0.338 & 0.320 / 0.349 & 0.395\\
MMM-only, frozen, trained readout & 0.376 / 0.418 & 0.487 / 0.615 & 0.298 / 0.357 & 0.350 / 0.369 & 0.409\\
GBDT, 28 features & 0.399 / 0.445 & 0.575 / 0.616 & 0.356 / 0.369 & 0.354 / 0.393 & 0.438\\
Logistic regr., 28 features & \textbf{0.413} / 0.440 & 0.586 / 0.607 & \underline{\textbf{0.363}} / 0.359 & 0.363 / 0.404 & 0.442\\
LOBRE (MMM+AAF), frozen & 0.406 / 0.434 & 0.592 / 0.623 & 0.345 / \textbf{0.384} & 0.361 / \textbf{0.419} & 0.446\\
LOBRE (MMM+AAF), fine-tuned & \textbf{0.413} / \underline{\textbf{0.446}} & \textbf{0.602} / \textbf{0.637} & 0.344 / 0.372 & \underline{\textbf{0.394}} / 0.407 & 0.452\\
\emph{AAF-only, frozen} & \underline{\emph{0.432}} / \emph{0.445} & \underline{\emph{0.623}} / \underline{\emph{0.643}} & \emph{0.353} / \underline{\emph{0.392}} & \emph{0.387} / \underline{\emph{0.427}} & \emph{0.463}\\
\bottomrule
\end{tabular}
\end{table}

\subsection{The contribution of AAF to frozen-encoder performance}
\label{subsec:aaf-results}

\leavevmode\rev{AAF trains the readout and also changes the encoder representation (Figure~\ref{fig:attribution}). Frozen LOBRE (MMM+AAF) scores 0.055 Macro-F1 above an MMM-only encoder pretrained with the same data and schedule (95\% CI [0.040, 0.069]), with gains on all six assets and in every task--budget cell. The frozen MMM-only model retains a pooler that received no pretraining supervision and performs comparably to the tuned scratch transformer ($-0.005$, CI [$-0.012$, 0.002]).}

\rev{Part of this gap is attributable to the readout, which MMM leaves untrained (Section~\ref{subsec:pretraining}). To isolate the contribution of the encoder body, we re-initialized both encoders' readouts and trained them on target labels (Section~\ref{subsec:aaf-ablation}, control (iii)). MMM+AAF still exceeds MMM-only by 0.039 (CI [0.033, 0.046], 44/48 pairs, 6/6 assets), with positive differences in all eight task--budget cells, meeting our predefined criterion for a representational effect. Training the readout improves MMM-only by 0.018 (CI [0.011, 0.026]), whereas AAF's pretrained readout performs comparably to one trained on target labels ($-0.002$, CI [$-0.007$, 0.003]). Together, these three terms account for the 0.055 gap. Even with a trained readout, MMM-only remains below both feature models ($-0.030$ and $-0.033$, 0/6 assets each).}

\rev{An encoder pretrained with AAF alone (one run) scores 0.017 above MMM+AAF (CI [0.013, 0.022], 41/48 pairs, 6/6 assets) and 0.072 above MMM-only (CI [0.057, 0.087], 6/6), showing no measurable benefit from adding MMM to AAF. Frozen AAF-only performance is comparable to or higher than that of fine-tuned LOBRE ($+0.011$, CI [0.003, 0.018], 5/6 assets, Wilcoxon $p=0.094$). We retain the submitted MMM+AAF checkpoint as the primary model because it was fixed before this ablation and is the only checkpoint evaluated on held-out assets, under fine-tuning and with a second seed. The ablation supports our central finding that AAF provides the transferable signal.}

\subsection{Pretraining versus tuned scratch training}
\label{subsec:low-data}

\begin{figure}[t]
\centering
\includegraphics[width=\textwidth]{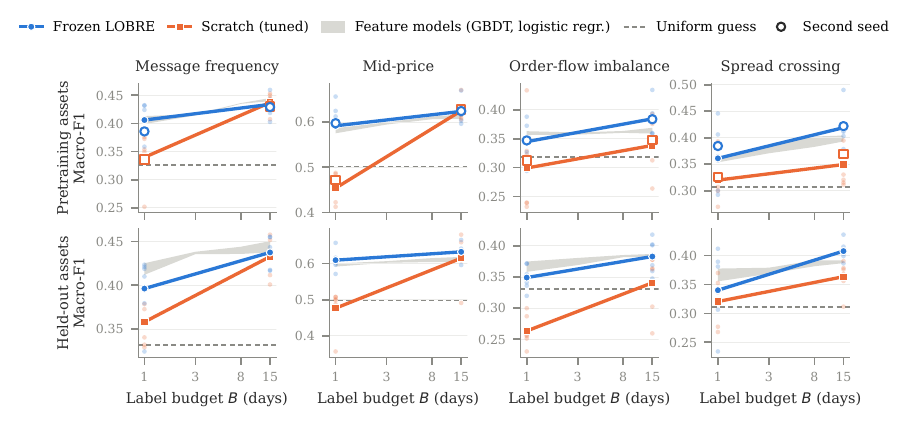}
\caption{\rev{Frozen LOBRE compared with the same transformer trained from scratch using its own selected learning rate, on main (top) and held-out (bottom) assets. Lines show means across assets, and faint points show individual assets. Open markers on the main assets show the second downstream seed. The shaded band spans the two feature models, and dashed lines indicate uniform random guessing. With more labels, the gap narrows for mid-price and message frequency but persists for OFI and spread crossing.}}
\label{fig:efficiency-results}
\end{figure}

\rev{Compared with the same transformer trained from scratch using its own selected learning rate, the frozen encoder gains a mean of 0.050 Macro-F1 on the main assets (95\% CI [0.036, 0.062], 6/6 assets) and 0.049 across all twelve assets (CI [0.041, 0.058], 12/12, sign and Wilcoxon $p<0.001$). The gain is largest with one day of labels and decreases by about 60\% with fifteen days, consistent with pretraining substituting for labeled data. It falls from $+0.073$ to $+0.028$ on the main assets and from $+0.069$ to $+0.027$ on held-out assets, with all four CIs above zero (Figure~\ref{fig:efficiency-results}). At $B=15$, scratch training matches frozen LOBRE only on mid-price and message frequency. The mid-price results illustrate the effect of label scarcity: scratch training scores below uniform random guessing at $B=1$ (0.454 vs 0.500), but reaches 0.625 at $B=15$, compared with 0.616 and 0.607 for the feature models (Table~\ref{tab:results}). At $B=1$, label scarcity therefore limits a training procedure that is effective with more labels.}

\rev{A second downstream seed reproduces the main-asset gap at both budgets: $+0.067$ at $B=1$ (CI [0.035, 0.099]) and \gSOneFifteen{} at $B=15$ (CI \gSOneFifteenCI{}, \gSOneFifteenAssets{} assets; Appendix~\ref{app:seeds-runs}). To distinguish the contribution of pretraining from that of freezing the base, we also evaluate a frozen random encoder with the same head and learning rate. It scores 0.075 below the pretrained encoder (CI [0.052, 0.091], 6/6 assets), indicating that the advantage comes from the pretrained weights.}

\subsection{Transfer to held-out and far assets}
\label{subsec:held-out}

\leavevmode\rev{On the six held-out assets, which contribute no pretraining messages, frozen LOBRE gains 0.048 Macro-F1 over tuned scratch training (CI [0.038, 0.060], 6/6 assets), similar to the gain on the main assets. Its performance is comparable to that of both feature models: $-0.001$ relative to gradient-boosted trees (CI [$-0.013$, 0.009]) and $-0.005$ relative to logistic regression (CI [$-0.015$, 0.005]; per-task results in Appendix Table~\ref{tab:app-feat-task}).
Frozen LOBRE also improves on tuned scratch training on the six far assets, which represent other sectors and are tested about six months later (\gFar{}, CI \gFarCI{}, \gFarAssets{} assets; at $B=1$: \gFarBOne{}, CI \gFarBOneCI{}). On these assets, frozen LOBRE \farGBDTverb{} gradient-boosted trees (\farGBDT{}, CI \farGBDTCI{}) and \farLRverb{} logistic regression (\farLR{}, CI \farLRCI{}; Appendix~\ref{app:far}).}

\subsection{Frozen versus fine-tuned adaptation}
\label{subsec:frozen}

\rev{The fine-tuning configuration (base learning rate $10^{-5}$, head learning rate $10^{-3}$) was selected from four variants, including LP-FT \citep{kumar2022finetuning}. Across two downstream seeds on the main assets, fine-tuning improves on frozen adaptation by \ftFrozenTwo{} (CI \ftFrozenTwoCI{}, \ftFrozenTwoAssets{} assets). On the held-out assets, the gain is \ftHeldFrozen{} (CI \ftHeldFrozenCI{}), and fine-tuned LOBRE matches the feature models (\ftHeldGBDT{} relative to gradient-boosted trees, CI \ftHeldGBDTCI{}; \ftHeldLR{} relative to logistic regression, CI \ftHeldLRCI{}; Appendix Table~\ref{tab:app-paired}). By comparison, the shared untuned schedule in the submitted version favoured freezing ($+0.041$; $+0.025$ after excluding fine-tuning runs that collapsed to a single class; Appendix~\ref{app:submitted}). The small gain from tuned fine-tuning quantifies the trade-off for reuse: a single frozen 2.35M-parameter base with a 0.13M-parameter head per task performs only \ftFrozenTwoAbs{} below a separate 2.48M-parameter model fine-tuned for each task.}

\section{Discussion and limitations}
\label{sec:discussion}

\leavevmode\rev{The results identify the pretraining objective, particularly its supervision of the pooled representation, as central to effective frozen reuse. MMM alone leaves the readout untrained and remains below the feature models even after the readout is trained on target labels, whereas AAF changes the token representation itself (Section~\ref{subsec:aaf-results}). An encoder intended for frozen reuse should therefore be pretrained with a loss on the representation used by downstream heads, although the evidence for this design principle is currently limited to order-book messages.}

\rev{\paragraph{Overlap between AAF targets and downstream labels.} AAF uses no downstream labels, but both its targets and the task labels are derived from future order flow. Its advantage does not follow the degree of target--label overlap (Table~\ref{tab:downstream-tasks}). The frozen-encoder gain over MMM-only is largest on mid-price, the task with the least overlap ($+0.108$, CI [0.076, 0.133], above the intervals for the other three tasks), and smallest on message frequency ($+0.028$), a high-overlap task. After both readouts are retrained, the representational gain is again largest on mid-price at $B=1$ ($+0.110$). The gain over MMM-only also persists as more target labels become available ($+0.054$ to $+0.056$), whereas it might decrease if AAF primarily anticipated the downstream targets. AAF is nevertheless designed for short-horizon order-flow tasks.}

\rev{\paragraph{Performance under atypical market conditions.} In a descriptive, post hoc analysis of existing runs (Appendix~\ref{app:conditions}), we classify a test window as atypical if its realized volatility, message rate or mean spread lies in the top decile of the corresponding distribution over the asset's last fifteen training days. On average, 42\% of an asset's test windows meet this definition. The frozen encoder gains $+0.051$ over tuned scratch training on these windows (CI [0.041, 0.063], 12/12 assets), similar to the gain on the remaining windows ($+0.050$; difference $+0.002$, CI [$-0.006$, 0.010]).}

\rev{\paragraph{Limitations.} \emph{Scope:} the main and held-out data cover twelve large-cap equities over about four months, with pretraining restricted to the six main assets. We additionally evaluate six far assets from other sectors in a later ten-day test period. All messages come from one exchange's feed, and the held-out and far evaluations combine asset and temporal shifts. \emph{Tasks:} all four tasks are short-horizon classification problems related to order flow; none is decoupled from it. While we did not define or evaluate distinct market regimes, the atypical windows above identify conditions unusual for each asset within a single ten-day test period. \emph{Comparators:} we compare against masked-message pretraining with identical data, but not against snapshot-level pretrained representations such as SimLOB or LOBench.\par
\emph{Variance:} frozen MMM+AAF adaptation, fine-tuning and scratch training use two downstream seeds on the main assets; all other results use one. Pretraining-seed variance is unmeasured. The representational decomposition, held-out and far transfer, fine-tuning, and DeepLOB and TABL comparisons all rely on the primary checkpoint, while AAF-only results rely on a single run. Each test period spans ten trading days. \emph{Coverage:} revised comparisons use $B\in\{1,15\}$. DeepLOB, TABL and objective controls were evaluated only on the main assets, while fine-tuning was evaluated on both main and held-out assets. No downstream LOBRE variant was trained on the full 75-day period. \emph{Scale:} neither the amount of pretraining data nor the model size was varied. \emph{Feature-based comparisons:} the frozen encoder matches but does not exceed the feature models on held-out assets; on far assets, it is below both, significantly only for logistic regression.}

\section{Conclusion}
\label{sec:conclusion}
\rev{We introduced \textsc{LOBRE}, a message-level transformer encoder for Level-3 order flow, and AAF, a label-free pretraining objective that trains its pooled representation to forecast aggregate future activity. With every comparator tuned, frozen LOBRE improves on training from scratch on all twelve main and held-out assets, including during atypical test windows, and on six additional assets from other sectors six months later. It also matches models using hand-crafted features on pretraining and held-out assets. The objective ablations identify AAF as the source of this transferability: masked message modeling alone yields a frozen encoder no better than training from scratch, whereas adding AAF improves the representation itself and AAF alone exceeds the feature models on pretraining assets. These findings support reusing a frozen message-level encoder across short-horizon forecasting tasks on large-cap equities in Nasdaq order-book data with limited labels. Future work should measure pretraining-seed variance, evaluate AAF-only on held-out assets and under fine-tuning, and test other exchanges, asset classes, market regimes and objectives decoupled from order flow.}

\section*{AI use statement}
We used generative AI tools to support background research, identify related work, and proofread and polish the manuscript for readability. All AI-produced text is manually reviewed and rewritten as needed for correctness.

We have not used generative AI tools to develop conceptual frameworks, propose or refine hypotheses, design or provide feedback on research methodology or experiments, implement methods, clean or reformat datasets, support qualitative or thematic data analysis, or interpret results. AI assistance with generating synthetic datasets, developing theoretical models, formulating or proving mathematical claims, writing proofs, or translation is not applicable to this work.

We take responsibility for all final content of this work.

\section*{Reproducibility statement}

Appendices~\ref{sec:pre-processing-details}--\ref{sec:downstream-tasks-details} specify preprocessing, representation construction, training procedures and hyperparameters, model architectures, dataset composition, downstream tasks, and evaluation. \rev{Appendix~\ref{app:protocol} lists each model's learning-rate grid, the validation-loss selection rule and the selected values, while Appendix~\ref{app:full-results} reports run-level statistics for each paired comparison.} The supplementary material contains a runnable smoke test of the end-to-end pipeline, covering model architecture, data preprocessing, MMM and AAF pretraining, checkpoint selection, and frozen-base downstream adaptation. The smoke test uses fabricated data, as we are not licensed to distribute the original data, and deliberately reduced models and training schedules. It allows readers to execute and inspect the procedure; it is not intended to reproduce the reported numerical results, which use the full configurations and data described in the paper and appendix.

\ificlrfinal
\subsubsection*{Acknowledgments}
The authors thank the Nasdaq Nordic Foundation for financial support through the project ``Deep Generative Models for Limit Order Book Markets with Applications to Optimal Execution and Spoofing Detection''.
\fi

\bibliography{references}
\bibliographystyle{iclr2027_conference}

\appendix
\section{Appendix}
\providecommand{\appfitbox}[1]{\resizebox{\ifdim\width>\linewidth\linewidth\else\width\fi}{!}{#1}}

\ifrevhighlight
\rev{In this revision, Sections~\ref{app:protocol}--\ref{app:compute} are new, and changed passages in Sections~\ref{sec:pre-processing-details}--\ref{sec:downstream-tasks-details} are shown in blue.}
\fi

\FloatBarrier
\subsection{Pre-processing}
\label{sec:pre-processing-details}

Pre-processing is performed independently for each asset--day, so neither
input windows nor inter-arrival times cross daily file boundaries. Each Nasdaq
message is aligned with its post-message ten-level LOB snapshot. We retain
regular market hours, identified by Nasdaq system-event markers, and event types
$a_i\in\{1,\ldots,5\}$ corresponding to submission, partial cancellation,
deletion, visible execution, and hidden execution. Events affecting levels
deeper than ten are discarded. All differences below are computed between
consecutive retained messages.

LOBRE represents each retained event using a categorical message token together
with continuous price, volume, and inter-arrival-time features. We use the side
convention $s_i=+1$ for bids and $s_i=-1$ for asks. Because hidden executions do
not provide a reliable side, their side is inferred from the preceding midpoint.
Let $q^{\mathrm{same}}_{i-1}$ and $q^{\mathrm{opp}}_{i-1}$ denote the previous
best quote on the message side and opposing side, respectively. With tick size
$\tau=100$ integer price units, we define
\[
d_i^{\mathrm{same}}
=s_i\frac{q^{\mathrm{same}}_{i-1}-p_i}{\tau},
\qquad
d_i^{\mathrm{opp}}
=s_i\frac{q^{\mathrm{opp}}_{i-1}-p_i}{\tau}.
\]
The categorical price component bins $d_i^{\mathrm{same}}$ using lower bounds
\[
(-\infty,-1,0,1,2,3,5,10,+\infty),
\]
whereas the continuous price feature uses the opposing-quote distance,
\[
\widetilde p_i
=
\frac{\log\!\left(
\min\{25,\max\{1,d_i^{\mathrm{opp}}\}\}
\right)}{\log 25}.
\]
Thus, the categorical and continuous price representations deliberately use
different reference quotes.

Volume is similarly represented through both categorical and continuous
features. The categorical volume bins use lower bounds
$(0,10,25,40,100,+\infty)$ shares, together with a binary indicator for volumes
exactly equal to one of the finite bin boundaries. The continuous volume is
linear below 100 shares and increasingly compressed above this point using a
geometrically saturating transformation with decay factor $0.99$, normalization
constant 200, and clipping at 1000 shares. This preserves resolution among
typical small orders while limiting the influence of extreme volumes.

Inter-arrival time is computed after filtering as
$\Delta t_i=t_i-t_{i-1}$, with $\Delta t_1=0$. In nanoseconds, let
$d_i=\operatorname{round}(m\Delta t_i)$, where $m$ converts timestamp units to
nanoseconds. With $\ell=10$ and $u=5\times10^8$, the continuous time feature is
\[
\widetilde{\Delta t}_i=
\frac{\log\!\left(\min\{u,\max\{\ell,d_i\}\}\right)-\log\ell}
{\log u-\log\ell}.
\]
The categorical token separately records $\mathbf{1}_{d_i=0}$.

The categorical token additionally records whether a cancellation, deletion,
or visible execution fully consumes the corresponding displayed price level,
determined by comparing the message with the preceding and current LOB
snapshots. The complete categorical identity is constructed in the fixed order
\[
(a_i,s_i,\operatorname{bin}_v,
\mathbf{1}_{\mathrm{round}},\operatorname{bin}_p,
\mathbf{1}_{\Delta t=0},\mathbf{1}_{\mathrm{level\ consumed}}).
\]
For visible executions the categorical price bin is set to zero, while for
hidden executions the categorical round-volume indicator is fixed to one;
these canonicalizations affect only token identity and not the continuous
features.

\rev{The vocabulary is fixed before model training. Message combinations whose occurrence rate exceeds $0.01\%$ in a
sample of unlabeled training-period days are retained, together with all executions and all type 1--3 messages in
the smallest price bins, which gives 665 message tokens. With \textsc{Unknown} and \textsc{Mask}, the vocabulary
has 667 entries.} Any unrecognized or sufficiently rare combination is mapped to \textsc{Unknown}, while
\textsc{Mask} is introduced only during masked-message pretraining. \rev{The frequency sample was drawn from the
training period only, and no labels or test-period data were used. We cannot verify retrospectively whether the
sample included days of the held-out assets. The only possible exposure is therefore which message combinations
receive their own token, not any message content.}

The final input associated with message $i$ is therefore
\[
\mathbf{x}_i=
\left(
c_i,\widetilde p_i,\widetilde v_i,
\widetilde{\Delta t}_i
\right),
\]
where $c_i$ is the categorical message token.

\FloatBarrier
\subsection{Training details}
\label{sec:training-details}

\paragraph{General setup.}
During training, samples are shuffled and the required classes are balanced by randomly downsampling each class to the frequency of the least common class; validation and test sets retain their natural class distributions. Models are trained with AdamW using batch size 32, weight decay $0.01$, and gradient clipping at global norm 1.0. Biases and normalization parameters are excluded from weight decay. \rev{Learning-rate schedules and training lengths for pretraining, for the submitted downstream experiments, and for the revised downstream protocol are given below.} Training stops after 10 epochs without improvement in validation loss. The checkpoint with the lowest validation loss is used for final test evaluation.

\paragraph{Pretraining.}
\rev{Pretraining uses the non-overlapping 512-message windows (stride 512) of all training days of the six main
assets, a peak learning rate of $10^{-4}$, a floor of $10^{-5}$ and 10,000 linear warmup updates. After warmup, the learning rate follows cosine decay with warm restarts: cycles of 15,000, 30,000, 60,000 and 120,000 updates, with each restart's peak halved relative to the floor, after which it stays at the floor. A run of five epochs (about $2.1\times10^5$ updates) ends in the fourth cycle, close to the floor. The primary MMM+AAF run was configured for 50 epochs and stopped on its wall-clock limit after about five; the MMM-only and AAF-only controls were trained for five epochs (Appendix~\ref{app:checkpoints}).}

\paragraph{Downstream, submitted version.}
\rev{The submitted experiments used a peak learning rate of $10^{-3}$ and a floor of $10^{-4}$ (not the
$5\times10^{-4}$ we stated), with 1,000 warmup updates and a one-hour wall-clock cap per run. The schedule also
depended on whether a checkpoint was loaded: pretrained arms decayed over 4,000 steps after warmup and then held
$10^{-4}$, whereas scratch, DeepLOB and TABL ran a warm-restart schedule whose first cycle (15,000 steps) kept the
learning rate near its peak for most of the run. At $B=1$ the warmup could outlast the run.}

\paragraph{Downstream, revised protocol (all revision results).}
\rev{All arms use 200 warmup steps, then cosine decay to $\mathrm{LR}_{\max}/10$; at least 3,000 optimizer steps and
otherwise up to 50 epochs; patience 10; and a 3-hour cap. Table~\ref{tab:app-lr-final} lists each arm's selected
learning rate (Appendix~\ref{app:protocol}). Batch size, weight decay, gradient clipping, class balancing and
checkpoint selection are as described above.}

\paragraph{Masked Message Modeling.}
For MMM, each message position is independently selected with probability
$0.20$. Among selected positions, approximately 10\% are replaced by a random
message, 9\% are left unchanged, and the remaining 81\% are explicitly masked.
Random replacement changes the categorical token and samples each continuous
component from $\mathcal{U}(0,1)$, while explicit masking replaces the token by
\textsc{Mask} and sets the continuous price, volume, and inter-arrival-time
features to $0.5$. The same corruption decision is applied jointly to all
components of a message, and corruption is resampled for every training batch.

The model predicts the original categorical token and continuous price, volume,
and inter-arrival time at selected positions. Token prediction uses
cross-entropy and the continuous outputs use mean squared error. The implemented
MMM loss is
\[
\mathcal{L}_{\mathrm{MMM}}
=
\frac{1}{4}
\left(
L_c + 15L_v + 45L_p + 25L_t
\right),
\]
where $L_c$ is token cross-entropy and $L_v$, $L_p$, and $L_t$ are the volume,
price, and inter-arrival-time regression losses. The multipliers are selected to balance the regression losses approximately equally while giving the token loss the biggest impact. Unselected positions do not contribute to the objective.

\paragraph{Corruption and temporal position.}
\rev{The RoPE coordinate $T_i$ (Appendix~\ref{sec:model-details}) is computed from the model input, so for corrupted
positions it uses the corrupted inter-arrival time: 0.5 for masked messages and $\mathcal{U}(0,1)$ for random
replacements. The time loss $L_t$ targets the original value. The original $\widetilde{\Delta t}_i$ of a masked
message therefore cannot be recovered from $T_i-T_{i-1}$. Each corrupted message shifts the temporal coordinates of
all later messages by $0.5-\widetilde{\Delta t}_i$ (or by the random draw minus $\widetilde{\Delta t}_i$).}

\paragraph{Aggregate Activity Forecasting.}
\rev{AAF trains the pooled sequence representation to predict aggregate market activity over the next
$o\in\{25, 50, 100\}$ messages after the input window. At each offset, the target contains eight quantities. Four
are signed net volumes, one per side (bid, ask) and depth region: messages at the best two levels, including those
that set a new best price, and messages at levels 3--10. Each sums the volume of new limit orders minus that of
cancellations, deletions and executions (messages without a side are excluded), divided by the mean visible depth of
the ten levels over the input window and multiplied by $L/o$. Two are the changes of the best ask and best bid prices
over the offset, divided by the mean spread over the input window. The last two are the elapsed time to the offset,
divided by the duration of the input window, and the number of visible executions, both multiplied by $L/o$.}

Each target $y$ is compressed using
\[
q(y)
=
\operatorname{sign}(y)
\left(1-\exp(-|y|/2)\right),
\]
and the forecast head uses a corresponding $\tanh$ output. AAF is optimized
using Smooth L1 loss over valid target values and multiplied with $\lambda_f=100$ to place it in the same range as the token loss $L_c$,
\[
\mathcal{L}_{\mathrm{AAF}}
=
\lambda_f\,\operatorname{SmoothL1}\left(
\widehat{\mathbf{Y}}_{\mathrm{forecast}},
\mathbf{Y}_{\mathrm{forecast}}
\right).
\]
The complete pretraining objective is
\[
\mathcal{L}_{\mathrm{pre}}
=
\mathcal{L}_{\mathrm{MMM}}
+
\mathcal{L}_{\mathrm{AAF}}.
\]

\paragraph{Objective ablations.}
\rev{The MMM-only checkpoint omits the AAF head and loss, and the AAF-only checkpoint omits the MMM heads and loss.
Both use the MMM+AAF data, learning rate, warmup and five epochs. Without AAF, no pretraining loss reads the pooled
output, so the attention pooler and layer mix keep their initial values. The submitted version used a different
MMM-only checkpoint (one epoch, a different learning rate and different pretraining data). Its mid-price comparison,
re-scored, is in Appendix~\ref{app:submitted}.}

\paragraph{Initialization and downstream adaptation.}
Fresh LOBRE models use truncated-normal weight initialization with standard
deviation $0.02$, zero biases, unit LayerNorm scales, and dropout probability
$0.1$. For downstream adaptation, matching pretrained parameters are transferred
to the new model while task-specific prediction heads are newly initialized.

In full fine-tuning, both the transferred LOBRE base and the downstream head
are optimized. In frozen-base adaptation, gradients are disabled for the entire
pretrained base, including the message embedding, transformer encoder, and
sequence pooler, and the base is kept in evaluation mode so that its dropout is
disabled. Only the task-specific prediction head is optimized.

\paragraph{Fine-tuning.}
\rev{The head uses peak learning rate $10^{-3}$ and the base $10^{-5}$, selected among base rates
$\{10^{-5}, 3\times10^{-5}, 10^{-4}\}$ and an LP-FT variant. The LP-FT variant \citep{kumar2022finetuning} trains only
the head for 500 optimizer steps with the base frozen and then unfreezes the base (base learning rate
$3\times10^{-5}$) within the same learning-rate schedule.}

\paragraph{Pooler-retrained control.}
\rev{The attention pooler and scalar layer mix are reset to exact uniform mean pooling and then trained together with
the head at the frozen-head learning rate ($10^{-4}$), with the rest of the base frozen. This trains 198,663
parameters, against 132,610 for the frozen head.}

\paragraph{Frozen random encoder.}
\rev{A randomly initialized base is frozen and read by the same head at the same learning rate.}

\FloatBarrier
\subsection{Model details}
\label{sec:model-details}

\paragraph{Architecture overview.}
LOBRE consists of a transferable transformer base followed by a lightweight
task-specific classification head. The configuration used in the experiments
has hidden dimension $H=256$, four transformer layers, four attention heads,
and feed-forward dimension 512. The model processes sequences of 512 messages
using a vocabulary of 667 categorical message tokens together with continuous
price and volume features. Absolute positional embeddings and LOB-snapshot
inputs are disabled; temporal position is represented through continuous
RoPE using scaled cumulative time delta. Dropout is 0.1 throughout the model.

\subsubsection{Message embedding}

For message $i$, the categorical token $c_i$ is mapped to a learned embedding
and added to a linear projection of the scaled volume and relative-price
features:
\[
\mathbf e_i
=
\operatorname{LayerNorm}
\left(
\mathbf E[c_i]
+
\mathbf W_c
\begin{pmatrix}
\widetilde v_i\\
\widetilde p_i
\end{pmatrix}
+
\mathbf b_c
\right).
\]
The resulting 256-dimensional representation is followed by dropout before
entering the encoder. Inter-arrival time is not embedded as a content feature;
instead, it determines temporal position inside self-attention.

\subsubsection{Continuous-time transformer encoder}

LOBRE uses four bidirectional transformer encoder layers with standard
multi-head scaled dot-product attention and GELU feed-forward blocks. To
represent irregular event timing, standard integer-position RoPE is replaced by
scaled and cumulative continuous-time RoPE. For message $i$, the temporal coordinate is the cumulative
scaled inter-arrival time
\[
T_i=\sum_{j=1}^{i}\widetilde{\Delta t}_j.
\]
These coordinates determine the rotations applied to the query and key vectors
inside each attention head. Consequently, attention receives information about
elapsed market time rather than only the number of intervening messages.

Each encoder layer contains four attention heads of dimension 64, followed by a
position-wise feed-forward network
$256\rightarrow512\rightarrow256$. Residual connections, LayerNorm, and dropout
are applied in both sublayers. The output of every encoder layer is retained for
subsequent sequence pooling.

\subsubsection{Multi-layer sequence pooling}

Rather than relying only on the final transformer layer, LOBRE learns a scalar
mixture of all four layer outputs. Let $\mathbf H^{(\ell)}$ denote the sequence
representation produced by layer $\ell$. The mixed representation is
\[
\widetilde{\mathbf H}
=
\gamma
\sum_{\ell=1}^{4}
w_\ell\mathbf H^{(\ell)},
\qquad
w_\ell
=
\frac{\exp(u_\ell)}
{\sum_{k=1}^{4}\exp(u_k)},
\]
where $u_\ell$ and $\gamma$ are learned parameters. The mixture is initialized
as an equal weighting of the encoder layers.

A learned attention pooler then reduces the mixed sequence to a single vector
\[
\mathbf z
=
\sum_{i=1}^{L}
\alpha_i\widetilde{\mathbf h}_i,
\qquad
\sum_{i=1}^{L}\alpha_i=1,
\]
where the attention weights $\alpha_i$ are produced using a learned global
query. \rev{The scalar mixture and attention pooler are part of the transferable LOBRE base. They are trained during
pretraining only when AAF is used. Under MMM-only pretraining they receive no gradient and remain at initialization:
the pooler's weights lie within $\pm2.2\%$ of uniform and the layer mix is exactly uniform. They are reused during
downstream adaptation, except in the pooler-retrained control (Appendix~\ref{sec:training-details}).}

\subsubsection{Downstream classification head}

For a task with $C$ classes, the pooled representation is passed through a
small residual feed-forward block,
\[
\mathbf r
=
\operatorname{LayerNorm}
\left(
\mathbf z
+
\mathbf W_o
\operatorname{GELU}
(\mathbf W_i\mathbf z+\mathbf b_i)
+
\mathbf b_o
\right),
\]
followed by dropout and a linear projection
$\mathbb R^{256}\rightarrow\mathbb R^C$. Classification is optimized with
cross-entropy loss.

The first-mid-price-move task uses $C=2$, while spread crossing,
order-flow imbalance, and message frequency use $C=3$. This output dimension is
the only architectural difference between their downstream LOBRE models.

\paragraph{Transferable and task-specific parameters.}
The shared LOBRE base contains approximately $2.35$ million parameters. The
downstream classification head adds approximately $0.13$ million parameters,
giving a total model size of approximately $2.48$ million parameters. In
frozen-base adaptation, only the task-specific head is optimized; in full
fine-tuning, both the shared base and downstream head are updated.
\rev{In the pooler-retrained control (Section~\ref{subsec:aaf-ablation}), 198,663 parameters are trained, against
132,610 for the frozen head.}

\FloatBarrier
\subsection{Data details}
\label{sec:data-details}

\paragraph{Dataset composition.}
After preprocessing, the dataset contains 12 assets (6 main and 6 held-out) observed over 94 trading days, giving 1,128 asset--days and 1.988 billion retained messages. An asset--day contains a median of 1,411,340 messages (range 20,912--6,167,595). The training, validation, and test partitions contain 75, 9, and 10 trading days, respectively, corresponding to 1.521, 0.197, and 0.270 billion messages.
\rev{The six far assets (Appendix~\ref{app:far}) are not included in these counts.}
The retained message stream consists of submission 48.3\%, partial cancellation 0.2\%, deletion 43.1\%, visible execution 6.0\%, and hidden execution 2.3\%.
Among messages with an assigned side, 49.5\% are bid-side and 50.5\% are ask-side.

\begin{table}[h]
\caption{Dataset composition by asset. Message counts are computed after
the preprocessing and filtering described in Appendix~\ref{sec:pre-processing-details}.\rev{ Far assets: Table~\ref{tab:app-far-data}.}}
\label{tab:data-details-assets}
\centering
\begin{tabular}{llrrrrr}
\toprule
\textbf{Asset} &
\textbf{Set} &
\textbf{Train} &
\textbf{Val.} &
\textbf{Test} &
\textbf{Messages (M)} &
\textbf{Median/day (M)} \\
\midrule
AAPL & Main & 75 & 9 & 10 & 149.7 & 1.46 \\
AMD & Main & 75 & 9 & 10 & 126.5 & 1.23 \\
AMZN & Main & 75 & 9 & 10 & 171.3 & 1.62 \\
ASML & Main & 75 & 9 & 10 & 52.7 & 0.53 \\
GOOG & Main & 75 & 9 & 10 & 248.8 & 2.56 \\
PLTR & Main & 75 & 9 & 10 & 180.7 & 1.75 \\
\midrule
INTC & Held-out & 75 & 9 & 10 & 137.5 & 1.33 \\
META & Held-out & 75 & 9 & 10 & 51.7 & 0.48 \\
MSFT & Held-out & 75 & 9 & 10 & 83.1 & 0.85 \\
NFLX & Held-out & 75 & 9 & 10 & 85.5 & 0.96 \\
NVDA & Held-out & 75 & 9 & 10 & 456.9 & 5.10 \\
TSLA & Held-out & 75 & 9 & 10 & 243.6 & 2.54 \\
\bottomrule
\end{tabular}
\end{table}

\begin{table}[h]
\caption{Natural downstream label distributions after non-overlapping
512-message sampling. Valid/day reports the median number of labeled
observations per asset--day with the minimum and maximum in brackets.
Training classes are subsequently balanced by downsampling during model
training; validation and test retain the natural distributions shown here.}
\label{tab:downstream-distributions}
\centering
\begin{tabular}{llrrp{0.22\linewidth}}
\toprule
\textbf{Task} &
\textbf{Split} &
\textbf{Valid obs.} &
\textbf{Valid/day} &
\textbf{Classes (\%)} \\
\midrule
message\_frequency & Train & 2,969,461 & 2,635 [40--12,046] & 0 30.5 / 1 36.7 / 2 32.8 \\
message\_frequency & Validation & 384,857 & 2,823 [647--11,898] & 0 30.7 / 1 36.9 / 2 32.5 \\
message\_frequency & Test & 527,940 & 3,925 [526--11,683] & 0 29.9 / 1 38.1 / 2 32.0 \\
\midrule
midprice\_first & Train & 2,969,461 & 2,635 [40--12,046] & 0 49.9 / 1 50.1 \\
midprice\_first & Validation & 384,857 & 2,823 [647--11,898] & 0 50.1 / 1 49.9 \\
midprice\_first & Test & 527,940 & 3,925 [526--11,683] & 0 50.1 / 1 49.9 \\
\midrule
order\_flow\_imbalance & Train & 2,969,461 & 2,635 [40--12,046] & 0 31.6 / 1 36.8 / 2 31.6 \\
order\_flow\_imbalance & Validation & 384,857 & 2,823 [647--11,898] & 0 31.3 / 1 37.4 / 2 31.3 \\
order\_flow\_imbalance & Test & 527,940 & 3,925 [526--11,683] & 0 31.0 / 1 38.1 / 2 30.8 \\
\midrule
spread\_cross\_horizon & Train & 2,969,461 & 2,635 [40--12,046] & 0 41.7 / 1 17.1 / 2 41.3 \\
spread\_cross\_horizon & Validation & 384,857 & 2,823 [647--11,898] & 0 41.6 / 1 17.4 / 2 41.1 \\
spread\_cross\_horizon & Test & 527,940 & 3,925 [526--11,683] & 0 42.5 / 1 15.9 / 2 41.6 \\
\bottomrule
\end{tabular}
\end{table}

\begin{table}[h]
\caption{Effective downstream training-set sizes under each target-data
budget. For each task and budget, values are summarized across target assets.
Counts are median [minimum--maximum]. Raw denotes all valid non-overlapping
labeled observations in the selected asset--days; balanced denotes the number
remaining after downsampling every class to the least frequent class.}
\label{tab:downstream-budget-sizes}
\centering
\appfitbox{%
\begin{tabular}{lrrrr}
\toprule
\textbf{Task} &
$\mathbf{B}$ &
\textbf{Raw observations} &
\textbf{Balanced observations} &
\textbf{Retained (\%)} \\
\midrule
message\_frequency & 1 & 2,172 [847--9,414] & 2,018 [498--9,009] & 90.5 \\
message\_frequency & 3 & 7,530 [2,760--31,969] & 7,168 [1,878--29,862] & 90.6 \\
message\_frequency & 8 & 21,020 [7,159--80,645] & 19,928 [4,377--74,838] & 91.9 \\
message\_frequency & 15 & 35,876 [12,138--134,454] & 32,080 [7,278--124,617] & 92.4 \\
\midrule
midprice\_first & 1 & 2,172 [847--9,414] & 2,114 [778--9,322] & 97.9 \\
midprice\_first & 3 & 7,530 [2,760--31,969] & 7,510 [2,702--31,882] & 99.1 \\
midprice\_first & 8 & 21,020 [7,159--80,645] & 20,828 [7,158--80,630] & 99.5 \\
midprice\_first & 15 & 35,876 [12,138--134,454] & 35,529 [12,122--134,284] & 99.5 \\
\midrule
order\_flow\_imbalance & 1 & 2,172 [847--9,414] & 1,910 [213--8,256] & 88.6 \\
order\_flow\_imbalance & 3 & 7,530 [2,760--31,969] & 6,891 [804--28,101] & 90.3 \\
order\_flow\_imbalance & 8 & 21,020 [7,159--80,645] & 18,442 [1,866--72,477] & 91.7 \\
order\_flow\_imbalance & 15 & 35,876 [12,138--134,454] & 32,966 [3,429--122,436] & 94.7 \\
\midrule
spread\_cross\_horizon & 1 & 2,171 [847--9,413] & 543 [180--6,072] & 23.8 \\
spread\_cross\_horizon & 3 & 7,530 [2,759--31,968] & 2,038 [639--16,926] & 25.0 \\
spread\_cross\_horizon & 8 & 21,018 [7,155--80,642] & 5,222 [1,692--41,511] & 24.7 \\
spread\_cross\_horizon & 15 & 35,871 [12,129--134,449] & 11,056 [3,162--66,879] & 29.3 \\
\bottomrule
\end{tabular}}
\end{table}

\FloatBarrier
\subsection{Baseline configurations}
\label{app:model-details-baselines}

\paragraph{DeepLOB and TABL.}
\rev{The baselines operate on reconstructed book snapshots with 40 features (price and volume at the ten best levels
on each side). TABL uses 512 snapshots, and DeepLOB uses its original input length of 100.} For a task with $C$
classes, both models output $C$ logits and are trained end-to-end with cross-entropy loss. Unlike LOBRE, neither
baseline uses self-supervised pretraining or a reusable frozen representation. Both models are initialized
independently for each downstream task and trained with all parameters unfrozen. \rev{In the submitted version,
DeepLOB applied a BatchNorm layer over raw price and volume levels, with statistics accumulated in training. The
revised DeepLOB normalizes each input window separately. Both models are trained from scratch with the revised
protocol (Appendix~\ref{sec:training-details}) and their own learning rates, selected on validation loss: DeepLOB
$3\times10^{-4}$ (interior of $\{10^{-4}, 3\times10^{-4}, 10^{-3}\}$) and TABL $3\times10^{-3}$ (interior of
$\{10^{-4}, \dots, 10^{-2}\}$; at $10^{-2}$ TABL collapses to the uniform prediction in 9 of 12 sweep cells;
Appendix~\ref{app:protocol}). In the submitted runs, DeepLOB predicted a single class in 19 of 48 runs. After the
revision it does so in 4 of 48 (Appendix~\ref{app:submitted}).}

\paragraph{DeepLOB architecture.}
DeepLOB follows the convolutional--recurrent architecture of
\citet{zhang2019deeplob}. The \rev{$100\times40$} snapshot sequence is first
\rev{normalized per input window} and processed by a convolutional feature extractor that progressively
combines information across book levels and neighboring time steps. An
inception-style module then applies multiple temporal receptive fields in
parallel, producing a sequence of 192-dimensional features. These features are
passed to a single-layer LSTM with hidden dimension 64, and the final recurrent
state is mapped to the $C$ output classes. The configuration used here contains
approximately $0.14$ million trainable parameters, independent of the input length, and does not use dropout.

\paragraph{TABL architecture.}
TABL follows the bilinear attention architecture of
\citet{tran2019tabl}. The $512\times40$ input is first processed by the model's
bilinear input-normalization module and subsequently by two bilinear
transformation layers that reduce the temporal and feature dimensions. A final
temporal-attention bilinear layer produces the $C$ class logits. ReLU
activations are used between the intermediate transformations. The configuration
used here contains approximately $0.09$ million trainable parameters and does
not use dropout.

\paragraph{Hand-crafted feature baselines.}
\rev{Two non-deep baselines use 28 hand-crafted microstructure features computed from the same 512-message input
window, with prices in ticks: the last and the mean spread; mid-price changes over the last 10, 50, 100, 200 and 511
messages; the number of mid-price changes and their realized size (square root of the summed squared changes); depth
imbalance $(V^{\mathrm{bid}}-V^{\mathrm{ask}})/(V^{\mathrm{bid}}+V^{\mathrm{ask}})$ at the last message over 1, 3, 5 and
10 levels, and at the best level averaged over the last 50 messages; best-quote order-flow imbalance
\citep{cont2014priceimpact} summed over the last 10, 50, 100 and 511 messages and divided by the mean best-level depth;
log depth at the best level and over the best five levels; the last value, last-50 mean, mean and standard deviation
of the inter-message time; the last-50 and window means of the volume; and the mean and standard deviation of the
price difference. Gradient-boosted trees (histogram-based; learning rate
$\{0.05, 0.1\}$, $\{15, 63\}$ leaves, $\{200, 500\}$ iterations) and logistic regression ($C\in\{0.01, 0.1, 1,
10\}$) are each selected by validation log loss. They use the same windows, labels, class balancing and day splits
as the neural models; the test sets are identical to those of the frozen encoder in all 96 (task, asset, budget)
cells (same number of test samples and class shares). We fitted 384 models on the twelve assets (4 tasks $\times$ 12 assets $\times$
$B\in\{1,3,8,15\}$ $\times$ 2 models, seed 0), none of which collapsed to a single class, and \farFeatModels{} on the far assets at $B\in\{1,15\}$ (Appendix~\ref{app:far}; test sets identical to the frozen encoder's in \farFeatIdentical{} cells).
Tables~\ref{tab:app-feat-abs}--\ref{tab:app-feat-budget} give their absolute scores and their paired comparisons
with the frozen encoder by task and by budget. Comparisons with the feature model selected per cell by validation log loss (logistic regression in 65 of 96 cells, GBDT in 31) are in Table~\ref{tab:app-paired}. On the held-out assets the frozen encoder is ahead of both feature models on mid-price ($+0.016$, $+0.019$) and behind both on message frequency ($-0.014$, $-0.015$), with intervals excluding zero (Table~\ref{tab:app-feat-task}).}

\begin{table}[h]
\caption{Feature baselines: absolute Macro-F1 (mean over six assets) at $B = 1 / 3 / 8 / 15$ labeled days, seed 0.}
\label{tab:app-feat-abs}
\centering
\small
\appfitbox{%
\begin{tabular}{llcccc}
\toprule
\textbf{Model} & \textbf{Assets} & \textbf{Msg.\ frequency} & \textbf{Mid-price} & \textbf{OFI} & \textbf{Spread crossing} \\
\midrule
GBDT & main & 0.399 / 0.416 / 0.436 / 0.445 & 0.575 / 0.599 / 0.612 / 0.616 & 0.356 / 0.361 / 0.363 / 0.369 & 0.354 / 0.371 / 0.383 / 0.393 \\
Log.\ regr. & main & 0.413 / 0.414 / 0.435 / 0.440 & 0.586 / 0.594 / 0.606 / 0.607 & 0.363 / 0.357 / 0.360 / 0.359 & 0.363 / 0.385 / 0.402 / 0.404 \\
GBDT & held-out & 0.412 / 0.435 / 0.444 / 0.450 & 0.591 / 0.606 / 0.615 / 0.618 & 0.358 / 0.369 / 0.382 / 0.387 & 0.355 / 0.369 / 0.382 / 0.387 \\
Log.\ regr. & held-out & 0.425 / 0.438 / 0.436 / 0.438 & 0.600 / 0.602 / 0.604 / 0.604 & 0.375 / 0.381 / 0.385 / 0.383 & 0.378 / 0.379 / 0.392 / 0.392 \\
\bottomrule
\end{tabular}}
\end{table}

\begin{table}[h]
\caption{Frozen MMM+AAF encoder minus each feature model, per task ($B\in\{1,15\}$, 12 pairs per row): mean
$\Delta$ (assets of six favouring the frozen encoder) [95\% paired bootstrap CI over assets and test days].}
\label{tab:app-feat-task}
\centering
\small
\appfitbox{%
\begin{tabular}{llll}
\toprule
\textbf{Assets} & \textbf{Task} & \textbf{vs GBDT} & \textbf{vs logistic regression} \\
\midrule
main & message frequency & $-0.002$ (3/6) [$-0.015$, 0.009] & $-0.006$ (2/6) [$-0.021$, 0.007] \\
main & mid-price & $+0.012$ (5/6) [$-0.004$, 0.024] & $+0.011$ (5/6) [$-0.001$, 0.021] \\
main & OFI & $+0.002$ (3/6) [$-0.012$, 0.017] & $+0.004$ (3/6) [$-0.007$, 0.017] \\
main & spread crossing & $+0.017$ (6/6) [0.007, 0.025] & $+0.007$ (4/6) [$-0.011$, 0.024] \\
held-out & message frequency & $-0.014$ (1/6) [$-0.031$, $-0.001$] & $-0.015$ (1/6) [$-0.029$, $-0.002$] \\
held-out & mid-price & $+0.016$ (5/6) [0.003, 0.029] & $+0.019$ (6/6) [0.007, 0.029] \\
held-out & OFI & $-0.007$ (2/6) [$-0.022$, 0.005] & $-0.013$ (1/6) [$-0.027$, $-0.000$] \\
held-out & spread crossing & $+0.003$ (2/6) [$-0.013$, 0.017] & $-0.011$ (2/6) [$-0.024$, 0.004] \\
\bottomrule
\end{tabular}}
\end{table}

\begin{table}[h]
\caption{Frozen and fine-tuned MMM+AAF encoder minus GBDT by budget, main assets, 24 pairs per row.}
\label{tab:app-feat-budget}
\centering
\small
\appfitbox{%
\begin{tabular}{lrrrrl}
\toprule
\textbf{Arm} & $\mathbf{B}$ & \textbf{Mean $\Delta$} & \textbf{Pair wins} & \textbf{Asset wins} & \textbf{95\% CI} \\
\midrule
Frozen & 1 & $+0.005$ & 15 & 4/6 & [$-0.005$, 0.012] \\
Frozen & 15 & $+0.009$ & 19 & 6/6 & [0.003, 0.015] \\
Fine-tuned & 1 & $+0.017$ & 18 & 5/6 & [0.006, 0.026] \\
Fine-tuned & 15 & $+0.010$ & 17 & 5/6 & [$-0.002$, 0.021] \\
\bottomrule
\end{tabular}}
\end{table}

\FloatBarrier
\subsection{Downstream task details}
\label{sec:downstream-tasks-details}

All downstream labels are constructed independently within each security--day
from market activity occurring strictly after the final message of the input
sequence. Horizons below count retained messages unless otherwise stated. For
the price-based tasks, the daily tick size $\tau$ is inferred as the smallest
nonzero change in either the best bid or best ask. Let $a_i$ and $b_i$ denote
the best ask and bid after message $i$, and define the midpoint in ticks as
\[
m_i=\frac{a_i+b_i}{2\tau}.
\]

\subsubsection{First mid-price move}

The mid-price task predicts the direction of the first subsequent midpoint move
of at least half a tick. Starting from $m_i$, we define
\[
y_i=
\begin{cases}
0, & \text{if } m_{i+h}\leq m_i-0.5 \text{ is reached first},\\
1, & \text{if } m_{i+h}\geq m_i+0.5 \text{ is reached first}.
\end{cases}
\]
The search is limited to approximately $10^4$ subsequent messages. Samples for
which neither threshold is reached within the available horizon are excluded.
The resulting binary classes correspond to down and up. Because a one-tick
movement in either best quote changes the midpoint by half a tick, this target
captures the direction of the next observable midpoint movement while allowing
its realization horizon to vary.

\subsubsection{Spread crossing}

The spread-crossing task predicts whether either side of the future book moves
beyond the opposite quote observed at the end of the input. Within the next
500 messages, a bearish crossing occurs when
\[
\frac{a_{i+h}}{\tau}
\leq
\frac{b_i}{\tau}-1,
\]
and a bullish crossing occurs when
\[
\frac{b_{i+h}}{\tau}
\geq
\frac{a_i}{\tau}+1.
\]
The target is
\[
y_i=
\begin{cases}
0, & \text{if a bearish crossing occurs first},\\
2, & \text{if a bullish crossing occurs first},\\
1, & \text{if neither occurs within 500 messages}.
\end{cases}
\]
Samples without sufficient future observations to determine the 500-message
outcome are excluded.

\subsubsection{Order-flow imbalance}

The order-flow imbalance task measures future signed order flow near the top of
the book. Beginning after message $i$, we collect the next 100 eligible events,
where eligible events are submissions, cancellations, deletions, and visible
executions affecting levels 1--3.

For event $j$, define signed volume
\[
q_j=
\begin{cases}
+v_j, & a_j=1 \quad \text{(submission)},\\
-v_j, & a_j\in\{2,3,4\}
\quad \text{(cancellation, deletion, or execution)}.
\end{cases}
\]
Using $s_j=+1$ for bids and $s_j=-1$ for asks, let
\[
B_i=\sum_{j\in\mathcal H_i}q_j\mathbf{1}[s_j=+1],
\qquad
A_i=\sum_{j\in\mathcal H_i}q_j\mathbf{1}[s_j=-1],
\]
and
\[
\bar v_i=
\frac{1}{|\mathcal H_i|}
\sum_{j\in\mathcal H_i}|v_j|,
\]
where $\mathcal H_i$ contains the 100 eligible future events. The label is
\[
y_i=
\begin{cases}
2, &
B_i\geq3A_i
\ \text{and}\
B_i-A_i\geq10\bar v_i,
\\
0, &
A_i\geq3B_i
\ \text{and}\
A_i-B_i\geq10\bar v_i,
\\
1, & \text{otherwise}.
\end{cases}
\]
Classes 0, 1, and 2 therefore represent ask-side dominance, neutral flow, and
bid-side dominance, respectively. The two conditions require both relative
dominance and a difference large relative to typical message volume.

\subsubsection{Message frequency}

The message-frequency task compares recent and subsequent message arrival rates.
Let
\[
\ell_j=\log(1+\Delta t_j),
\]
where $\Delta t_j$ is the inter-arrival time in nanoseconds. We compare the mean
log inter-arrival time over the preceding 500 messages,
\[
\bar\ell_i^{\mathrm{past}}
=
\frac{1}{500}
\sum_{j=i-499}^{i}\ell_j,
\]
with that over the next 100 messages,
\[
\bar\ell_i^{\mathrm{future}}
=
\frac{1}{100}
\sum_{j=i+1}^{i+100}\ell_j.
\]
Defining
\[
\delta_i=
\bar\ell_i^{\mathrm{future}}
-
\bar\ell_i^{\mathrm{past}},
\qquad
\kappa=\log(1.75),
\]
the target is
\[
y_i=
\begin{cases}
0, & \delta_i\leq-\kappa
\quad \text{(faster)},\\
2, & \delta_i\geq\kappa
\quad \text{(slower)},\\
1, & |\delta_i|<\kappa
\quad \text{(no substantial change)}.
\end{cases}
\]
Thus, the directional classes correspond approximately to at least a
$1.75\times$ multiplicative change in the geometric mean of
$1+\Delta t$. The logarithmic formulation makes proportional increases and
decreases comparable while remaining well defined for simultaneous messages.

\FloatBarrier
\subsection{Revised protocol and learning-rate selection}
\label{app:protocol}

All revision results use the downstream protocol of Appendix~\ref{sec:training-details}. Each arm's peak learning rate
was selected on validation loss in a sweep over 12 cells: three sweep assets (AAPL, AMD, PLTR) $\times$ two tasks
(mid-price, OFI) $\times$ $B\in\{1,15\}$, seed 0. Within each arm $\times$ task $\times$ asset $\times$ budget cell, the
candidate values are ranked by validation loss, and the value with the lowest mean rank over the 12 cells is selected.
Test scores were never used for selection; Table~\ref{tab:app-lr-sweep} shows test Macro-F1 for information only.

The sweeps used 228 runs: 192 in the first round, 24 in a first edge extension and 12 in a second. The first round put
four of five selected values at the edge of their grid. Two edges were kept: the frozen head's validation loss changes
by at most 0.0014 across a tenfold range of learning rates, and the four fine-tuning variants are within 0.003 of each
other in validation loss. The other two grids were extended (Table~\ref{tab:app-lr-ext}). Scratch training plateaus:
$3\times10^{-5}$, $10^{-4}$ and $3\times10^{-4}$ are within 0.002 in validation loss (wins 4/4/3), and the rank rule
selects $3\times10^{-5}$. TABL improved up to $3\times10^{-3}$; at $10^{-2}$ it stops at chance-level validation loss in
9 of 12 cells, which leaves $3\times10^{-3}$ as an interior optimum. The comparators thus received at least as many
learning-rate values as our frozen head: scratch 4, TABL 5, fine-tuning 4 variants including LP-FT, DeepLOB 3 and the
frozen head 3. Table~\ref{tab:app-lr-final} lists the selected values.

Of the 336 runs of the comparator grid and the held-out frozen panel, 48 stopped at the 3-hour cap, all but one at
$B=1$ (frozen head 13, scratch 8, frozen random encoder 8, TABL 7, DeepLOB 6, fine-tuning 6). These runs had trained a
median of 136 epochs, and their best epoch was a median of 108 epochs before the stop, so the cap did not cut learning
short.

\begin{table}[h]
\caption{Learning-rate sweep, first round (12 cells per variant: AAPL, AMD, PLTR $\times$ mid-price (MP), OFI
$\times$ $B\in\{1,15\}$, seed 0). Rank: mean rank of validation loss within each cell. Validation losses of the
uninformative prediction: $\ln 2=0.693$ (MP), $\ln 3=1.099$ (OFI). Bold: selected in this round. Test Macro-F1 is
shown for information only and was not used for selection. ``Random'' denotes scratch training.}
\label{tab:app-lr-sweep}
\centering
\appfitbox{%
\begin{tabular}{llrrrrrrrrr}
\toprule
\textbf{Arm} & \textbf{Variant} & \textbf{Rank} & \textbf{Wins/12} & \textbf{Val.\ loss MP} & \textbf{Val.\ loss OFI} & \textbf{Val.\ F1 MP} & \textbf{Val.\ F1 OFI} & \textbf{Collapsed} & \textbf{Test F1 MP} & \textbf{Test F1 OFI} \\
\midrule
Frozen head & \textbf{lr 1e-4} & 1.33 & 9 & 0.6496 & 1.0834 & 0.608 & 0.377 & 0 & 0.609 & 0.368 \\
Frozen head & lr 3e-4 & 2.00 & 2 & 0.6502 & 1.0840 & 0.608 & 0.368 & 0 & 0.609 & 0.353 \\
Frozen head & lr 1e-3 & 2.67 & 1 & 0.6510 & 1.0846 & 0.601 & 0.370 & 0 & 0.609 & 0.356 \\
Random & \textbf{lr 1e-4} & 1.58 & 7 & 0.6700 & 1.0919 & 0.551 & 0.300 & 1 & 0.544 & 0.286 \\
Random & lr 3e-4 & 1.83 & 4 & 0.6718 & 1.0928 & 0.561 & 0.314 & 0 & 0.559 & 0.309 \\
Random & lr 1e-3 & 2.58 & 1 & 0.6851 & 1.0969 & 0.402 & 0.223 & 8 & 0.408 & 0.211 \\
Fine-tuning & \textbf{base 1e-5} & 2.33 & 4 & 0.6387 & 1.0871 & 0.622 & 0.355 & 0 & 0.618 & 0.350 \\
Fine-tuning & base 3e-5 & 2.50 & 2 & 0.6361 & 1.0877 & 0.626 & 0.353 & 0 & 0.623 & 0.347 \\
Fine-tuning & LP-FT, base 3e-5 & 2.50 & 3 & 0.6384 & 1.0867 & 0.623 & 0.361 & 0 & 0.622 & 0.355 \\
Fine-tuning & base 1e-4 & 2.67 & 3 & 0.6358 & 1.0877 & 0.625 & 0.344 & 0 & 0.628 & 0.337 \\
DeepLOB & lr 1e-4 & 2.50 & 1 & 0.6862 & 1.0962 & 0.539 & 0.352 & 0 & 0.540 & 0.346 \\
DeepLOB & \textbf{lr 3e-4} & 1.50 & 7 & 0.6790 & 1.0928 & 0.556 & 0.361 & 0 & 0.555 & 0.350 \\
DeepLOB & lr 1e-3 & 2.00 & 4 & 0.6870 & 1.0941 & 0.530 & 0.359 & 0 & 0.542 & 0.347 \\
TABL & lr 1e-4 & 2.75 & 1 & 0.7105 & 1.1160 & 0.504 & 0.340 & 0 & 0.508 & 0.338 \\
TABL & lr 3e-4 & 2.08 & 1 & 0.7067 & 1.1131 & 0.513 & 0.346 & 0 & 0.519 & 0.340 \\
TABL & \textbf{lr 1e-3} & 1.17 & 10 & 0.7000 & 1.1101 & 0.522 & 0.348 & 0 & 0.527 & 0.344 \\
\bottomrule
\end{tabular}}
\end{table}

\begin{table}[h]
\caption{Edge extensions of the learning-rate sweep. Top: first extension (scratch at $3\times10^{-5}$, TABL at
$3\times10^{-3}$), ranks recomputed over all values. Bottom: second extension (TABL at $10^{-2}$); ``at chance'' counts
cells whose validation loss is within 0.002 of the uniform-prediction loss. Bold: final selection.}
\label{tab:app-lr-ext}
\centering
\small
\appfitbox{%
\begin{tabular}{llrrrrrrr}
\toprule
\textbf{Arm} & \textbf{Variant} & \textbf{Rank} & \textbf{Wins/12} & \textbf{Val.\ loss MP} & \textbf{Val.\ loss OFI} & \textbf{Val.\ F1 MP} & \textbf{Val.\ F1 OFI} & \textbf{Collapsed} \\
\midrule
Random & \textbf{lr 3e-5} & 2.00 & 4 & 0.6715 & 1.0909 & 0.529 & 0.311 & 0 \\
Random & lr 1e-4 & 2.25 & 4 & 0.6700 & 1.0919 & 0.551 & 0.300 & 1 \\
Random & lr 3e-4 & 2.42 & 3 & 0.6718 & 1.0928 & 0.561 & 0.314 & 0 \\
Random & lr 1e-3 & 3.33 & 1 & 0.6851 & 1.0969 & 0.402 & 0.223 & 8 \\
TABL & lr 3e-3 & 1.58 & 9 & 0.6934 & 1.1108 & 0.539 & 0.337 & 0 \\
TABL & lr 1e-3 & 1.92 & 2 & 0.7000 & 1.1101 & 0.522 & 0.348 & 0 \\
TABL & lr 3e-4 & 2.83 & 1 & 0.7067 & 1.1131 & 0.513 & 0.346 & 0 \\
TABL & lr 1e-4 & 3.67 & 0 & 0.7105 & 1.1160 & 0.504 & 0.340 & 0 \\
\bottomrule
\end{tabular}}

\medskip
\appfitbox{%
\begin{tabular}{lrrrrrrrr}
\toprule
\textbf{TABL} & \textbf{Rank} & \textbf{Wins/12} & \textbf{At chance} & \textbf{Loss MP $B$=1} & \textbf{Loss MP $B$=15} & \textbf{Loss OFI $B$=1} & \textbf{Loss OFI $B$=15} & \textbf{F1 MP / OFI} \\
\midrule
\textbf{lr 3e-3} & 2.08 & 6 & 1 & 0.7160 & 0.6709 & 1.1283 & 1.0934 & 0.539 / 0.337 \\
lr 1e-2 & 2.17 & 6 & 9 & 0.6962 & 0.6931 & 1.0965 & 1.0958 & 0.388 / 0.264 \\
lr 1e-3 & 2.50 & 0 & 2 & 0.7207 & 0.6794 & 1.1244 & 1.0957 & 0.522 / 0.348 \\
lr 3e-4 & 3.58 & 0 & 3 & 0.7230 & 0.6905 & 1.1271 & 1.0991 & 0.513 / 0.346 \\
lr 1e-4 & 4.67 & 0 & 1 & 0.7213 & 0.6997 & 1.1304 & 1.1017 & 0.504 / 0.340 \\
\bottomrule
\end{tabular}}
\end{table}

\begin{table}[h]
\caption{Selected downstream learning rates (peak / floor; floor $=$ peak$/10$). The frozen-head rate is used by every
frozen-head arm: MMM+AAF, MMM-only, AAF-only, the frozen random encoder and the pooler-retrained control.}
\label{tab:app-lr-final}
\centering
\small
\appfitbox{%
\begin{tabular}{llrl}
\toprule
\textbf{Family} & \textbf{Peak / floor} & \textbf{Values tried} & \textbf{Position in grid} \\
\midrule
Frozen head & $10^{-4}$ / $10^{-5}$ & 3 & lower edge (validation loss flat within 0.0014) \\
Scratch & $3\times10^{-5}$ / $3\times10^{-6}$ & 4 & lower edge of the extended grid (plateau within 0.002) \\
Fine-tuning & head $10^{-3}$ / $10^{-4}$; base $10^{-5}$ & 4 variants & lower edge (variants within 0.003) \\
DeepLOB (window norm) & $3\times10^{-4}$ / $3\times10^{-5}$ & 3 & interior \\
TABL & $3\times10^{-3}$ / $3\times10^{-4}$ & 5 & interior (after the second extension) \\
\bottomrule
\end{tabular}}
\end{table}

\FloatBarrier
\subsection{Pretraining checkpoints, controls and decision rules}
\label{app:checkpoints}

Table~\ref{tab:app-checkpoints} lists the four pretraining checkpoints used in the paper. The primary MMM+AAF
checkpoint is the one evaluated in the submitted version; every transfer, held-out and adaptation comparison uses
it. It was selected by pretraining validation loss, before any downstream evaluation. Pretraining-seed variance is not measured in this paper.

\begin{table}[h]
\caption{Pretraining checkpoints. The first three share the data (six main assets, training period), the peak and floor
learning rates ($10^{-4}$, $10^{-5}$) and 10,000 warmup updates. Layer mix: whether the checkpoint contains layer-mix
weights, and whether pretraining trained them.}
\label{tab:app-checkpoints}
\centering
\small
\appfitbox{%
\begin{tabular}{p{2.6cm}lp{2.6cm}p{2.0cm}p{1.9cm}p{2.6cm}}
\toprule
\textbf{Checkpoint} & \textbf{Objective} & \textbf{Pooler input in pretraining} & \textbf{Layer mix} & \textbf{Length} & \textbf{Used for} \\
\midrule
MMM+AAF (primary) & MMM+AAF & learned layer mix & present, trained & $\approx$5 epochs (time limit) & all primary results \\
MMM-only (matched) & MMM & not read & present, at initialization & 5 epochs & objective controls (i), (iii) \\
AAF-only & AAF & learned layer mix & present, trained & 5 epochs & objective control (ii) \\
MMM-only (submitted) & MMM & not read & present, at initialization & 1 epoch; other data; LR $5\times10^{-4}$ & submitted comparison only (Appendix~\ref{app:submitted}) \\
\bottomrule
\end{tabular}}
\end{table}

\paragraph{Decision rules.}
Each rule below was fixed at the point stated and was applied as written. Thresholds: 0.030 Macro-F1 for an effect we
call real and 0.015 for one we call negligible. All statistics are paired over the 48 main-asset cells (4 tasks $\times$ $B\in\{1,15\}$ $\times$ 6 assets) unless stated, with a 95\%
bootstrap interval from 2,000 resamples over assets and test days. Table~\ref{tab:app-chronology} gives the order of
events.

\emph{(1) Readout control.} With $\Delta_{\mathrm{rep}}$ = MMM+AAF $-$ MMM-only, both with the pooler and layer mix
retrained on the labels, we conclude that AAF shapes the representation itself if $\Delta_{\mathrm{rep}}\ge+0.030$, its
interval is above zero and at least 5/6 assets favour MMM+AAF. A positive effect of at least $+0.015$ with its interval
above zero would have been reported as AAF improving both the representation and the readout, and anything smaller as a
readout effect. A statement about the pretrained readout is added only if $\Delta_{\mathrm{pre}}$ = MMM+AAF frozen
$-$ MMM+AAF with retrained pooler is at least $0.015$ in either direction with its interval excluding zero. Fixed
before any result of the pooler-retrained MMM+AAF arm was collected or read. Outcome: representation effect
($\Delta_{\mathrm{rep}}=+0.039$, CI [0.033, 0.046], 6/6 assets); no readout statement ($\Delta_{\mathrm{pre}}=-0.002$,
CI [$-0.007$, 0.003]).

\emph{(2) Second downstream seed.} With $g_{s1}$ = frozen MMM+AAF $-$ tuned scratch at $B=1$, seed 1 (24 pairs): the $B=1$ gap
replicates if $g_{s1}\ge+0.030$, its interval is above zero and at least 5/6 assets agree; it is weaker if $g_{s1}>0$
otherwise, and not replicated if $g_{s1}\le0$. Fixed before any seed-1 scratch result existed; 12 frozen seed-1 runs
had been read (Appendix~\ref{app:provenance}). Outcome: replicates ($+0.067$, CI [0.035, 0.099], 5/6 assets).

\rev{\emph{(3) Far transfer, second-seed completion and held-out fine-tuning.} Fixed before any of these runs was submitted; every result is reported whatever it shows. A comparison is \emph{positive} if its mean $\Delta>0$, its interval excludes zero and at least 5/6 assets favour the first arm; \emph{negative} if its mean $\Delta<0$ and its interval excludes zero; otherwise \emph{level}. (3a) Far transfer, $g_{\mathrm{far}}$ = frozen MMM+AAF $-$ tuned scratch on the far assets (48 cells): the gain extends to the far assets if positive; a level result with mean $>0$ is reported as not established; a mean $\le0$ marks far transfer as the boundary of our claims. $g_{\mathrm{far}}$ at $B=1$ is reported and does not override (3a); frozen minus each feature model is read as above, level or below. (3b) Second seed at $B=15$, $g_{s1,15}$ = frozen MMM+AAF $-$ tuned scratch, seed 1 (24 cells): reproduction at $B=15$ is claimed only if positive. (3c) Fine-tuned $-$ frozen over the means of the two seeds (48 cells): positive, level or negative replaces the one-seed statement. (3d) Held-out fine-tuning: ``exceeds the feature models'' only if fine-tuned minus each feature model is positive. Missing cells: complete pairs only, with the pair count stated; no reading from fewer than five assets. Outcomes: (3a) positive (frozen minus GBDT level, minus logistic regression negative), (3b) positive, (3c) positive, (3d) level for both feature models.}

\paragraph{AAF-only control.}
The frozen AAF-only encoder exceeds the frozen MMM+AAF encoder by $+0.017$ (CI [0.013, 0.022], 6/6 assets) and frozen
MMM-only by $+0.072$ (CI [0.057, 0.087], 6/6 assets; Table~\ref{tab:app-paired}). We read the first difference as MMM adding nothing
on top of AAF, not as evidence that removing MMM improves transfer: the comparison involves one checkpoint per objective,
and pretraining-seed variance is not measured. On the downstream validation splits it is also ahead of MMM+AAF ($+0.013$ Macro-F1, lower validation loss; 5/6 assets; Wilcoxon $p=0.063$).

\begin{table}[h]
\caption{Order of decisions and events for the objective controls, the second downstream seed\rev{ and the far-transfer and fine-tuning comparisons}. Each row happened
after the rows above it.}
\label{tab:app-chronology}
\centering
\small
\appfitbox{%
\begin{tabular}{rp{12cm}}
\toprule
\textbf{\#} & \textbf{Decision or event} \\
\midrule
1 & The primary MMM+AAF checkpoint is used as the checkpoint of the submitted version. It was selected by pretraining validation loss, before any downstream evaluation. \\
2 & Rule (1) fixed; then the pooler-retrained MMM+AAF results are collected and read. \\
3 & Twelve AAF-only runs ($B=15$, mid-price and OFI), submitted ahead of the rest of the grid, are read; then the remaining 36 AAF-only runs are submitted. \\
4 & Rule (2) is fixed, before any seed-1 scratch result. \\
5 & \rev{Rule (3) is fixed; then the far-transfer, second-seed ($B=15$ and fine-tuning) and held-out fine-tuning runs are submitted.} \\
\bottomrule
\end{tabular}}
\end{table}

\FloatBarrier
\subsection{Run handling}
\label{app:provenance}
Fifteen runs were started twice with identical configurations; every analysis keeps the first-submitted copy. Twelve
AAF-only runs ($B=15$, mid-price and OFI) and twelve frozen seed-1 runs ($B=1$, mid-price and spread crossing) were
submitted ahead of their grids. The AAF-only runs were read before the remaining 36 were submitted
(Table~\ref{tab:app-chronology}); the seed-1 runs are part of the full seed-1 grid and were not re-run. Within every
reported grid, no run was excluded or selected on its result, and collapsed runs are included in every statistic
(without the one collapsed MMM-only run with retrained pooler, $\Delta_{\mathrm{rep}}=+0.038$, CI [0.032, 0.046]).
Jobs that failed before training were resubmitted unchanged: the first submission of the far-transfer, second-seed and
held-out fine-tuning grids (\farFailedJobs{} jobs) and 24 earlier seed-1 runs; one feature-baseline job was rerun with
more memory. Within each grid, a completed run was final.

\FloatBarrier
\subsection{Full results}
\label{app:full-results}
\label{sec:result-details}

Unless stated otherwise, results are on the six main assets, $B\in\{1,15\}$, downstream seed 0, ten test days, with 48
pairs per comparison. $\Delta$ is the Macro-F1 of the first arm minus that of the second on matched (task, budget,
asset) cells. Intervals are 95\% percentile bootstrap intervals from 2,000 resamples. Each resample draws the test days (calendar
days, one draw shared by all assets) and the assets with replacement, recomputes every run's Macro-F1 from its per-day
confusion matrices with the day weights, and averages the paired differences with the asset weights. A downstream seed
sets the Python, NumPy and PyTorch random states, and with them the initialization of the trained parameters, dropout,
class-balancing subsampling and data order; data splits and test windows do not depend on it. Asset wins count
the assets (of six, or twelve) on which the first arm is better on average. With six assets the smallest attainable
two-sided sign or Wilcoxon $p$ is 0.031 (0.0005 with twelve). ``MMM+AAF'' is the primary MMM+AAF checkpoint
(Appendix~\ref{app:checkpoints}); ``frozen'' and ``fine-tuned'' without qualifier refer to it.

\begin{table}[p]
\caption{All paired comparisons cited in Section~\ref{sec:results}. Pairs: matched (task, budget, asset) cells.
Sign / Wilcoxon $p$: two-sided tests over assets (``--'': not computed).}
\label{tab:app-paired}
\centering
\scriptsize
\setlength{\tabcolsep}{3pt}
\appfitbox{%
\begin{tabular}{p{5.1cm}lrrlrrl}
\toprule
\textbf{First arm $-$ second arm} & \textbf{Assets} & \textbf{Pairs} & \textbf{Mean $\Delta$} & \textbf{95\% CI} & \textbf{Pair wins} & \textbf{Asset wins} & \textbf{Sign / Wilc.\ $p$} \\
\midrule
\multicolumn{8}{l}{\emph{One scale: deep models, feature models and pretrained encoders}} \\
Frozen $-$ GBDT & main & 48 & $+0.007$ & [0.001, 0.012] & 34 & 6/6 & 0.031 / 0.031 \\
Frozen $-$ logistic regression & main & 48 & $+0.004$ & [$-0.002$, 0.009] & 31 & 5/6 & 0.22 / 0.094 \\
Frozen $-$ validation-selected feature model & main & 48 & $+0.001$ & [$-0.004$, 0.006] & 31 & 5/6 & 0.22 / 0.31 \\
Fine-tuned $-$ GBDT & main & 48 & $+0.014$ & [0.007, 0.020] & 35 & 6/6 & 0.031 / 0.031 \\
Fine-tuned $-$ logistic regression & main & 48 & $+0.010$ & [0.004, 0.017] & 33 & 5/6 & 0.22 / 0.063 \\
Fine-tuned $-$ validation-selected feature model & main & 48 & $+0.008$ & [0.001, 0.014] & 32 & 5/6 & 0.22 / 0.063 \\
Tuned scratch $-$ GBDT & main & 48 & $-0.043$ & [$-0.057$, $-0.027$] & -- & 0/6 & -- \\
Tuned DeepLOB $-$ GBDT & main & 48 & $-0.048$ & [$-0.063$, $-0.037$] & 3 & 0/6 & -- \\
Tuned TABL $-$ GBDT & main & 48 & $-0.052$ & [$-0.062$, $-0.043$] & 3 & 0/6 & -- \\
MMM-only, frozen $-$ GBDT & main & 48 & $-0.048$ & [$-0.064$, $-0.032$] & -- & 0/6 & -- \\
MMM-only, frozen $-$ logistic regression & main & 48 & $-0.051$ & [$-0.066$, $-0.037$] & -- & 0/6 & -- \\
MMM-only, retrained pooler $-$ GBDT & main & 48 & $-0.030$ & [$-0.042$, $-0.020$] & 8 & 0/6 & -- / 0.031 \\
MMM-only, retrained pooler $-$ logistic regression & main & 48 & $-0.033$ & [$-0.044$, $-0.024$] & 12 & 0/6 & -- / 0.031 \\
Frozen $-$ tuned DeepLOB & main & 48 & $+0.055$ & [0.045, 0.070] & 45 & 6/6 & 0.031 / 0.031 \\
Frozen $-$ tuned TABL & main & 48 & $+0.059$ & [0.048, 0.071] & 44 & 6/6 & 0.031 / 0.031 \\
AAF-only, frozen $-$ GBDT & main & 48 & $+0.024$ & [0.017, 0.030] & 41 & 6/6 & -- / 0.031 \\
AAF-only, frozen $-$ logistic regression & main & 48 & $+0.021$ & [0.014, 0.026] & 39 & 6/6 & -- / 0.031 \\
\midrule
\multicolumn{8}{l}{\emph{What makes the frozen encoder useful: AAF}} \\
MMM+AAF $-$ MMM-only (both frozen) & main & 48 & $+0.055$ & [0.040, 0.069] & 43 & 6/6 & -- / 0.031 \\
\quad same, $B=1$ & main & 24 & $+0.054$ & [0.037, 0.073] & -- & 6/6 & -- / 0.031 \\
\quad same, $B=15$ & main & 24 & $+0.056$ & [0.039, 0.074] & -- & 6/6 & -- / 0.031 \\
MMM-only, frozen $-$ tuned scratch & main & 48 & $-0.005$ & [$-0.012$, 0.002] & -- & 1/6 & -- \\
MMM-only, frozen $-$ frozen random encoder & main & 48 & $+0.020$ & [0.006, 0.033] & -- & 5/6 & -- \\
$\Delta_{\mathrm{rep}}$: MMM+AAF $-$ MMM-only, both with retrained pooler & main & 48 & $+0.039$ & [0.033, 0.046] & 44 & 6/6 & -- / 0.031 \\
$\Delta_{\mathrm{mmm}}$: MMM-only, retrained pooler $-$ frozen & main & 48 & $+0.018$ & [0.011, 0.026] & 37 & 6/6 & -- / 0.031 \\
$\Delta_{\mathrm{pre}}$: MMM+AAF frozen $-$ MMM+AAF retrained pooler & main & 48 & $-0.002$ & [$-0.007$, 0.003] & 19 & 3/6 & -- / 0.56 \\
(check) MMM+AAF frozen $-$ MMM-only, retrained pooler & main & 48 & $+0.037$ & [0.029, 0.047] & 40 & 6/6 & -- / 0.031 \\
$\Delta_{\mathrm{aaf}}$: AAF-only $-$ MMM+AAF (both frozen) & main & 48 & $+0.017$ & [0.013, 0.022] & 41 & 6/6 & -- / 0.031 \\
\quad same, $B=1$ & main & 24 & $+0.023$ & [0.015, 0.030] & 20 & 6/6 & -- / 0.031 \\
\quad same, $B=15$ & main & 24 & $+0.012$ & [0.006, 0.017] & 21 & 5/6 & -- / 0.063 \\
AAF-only $-$ MMM-only (both frozen) & main & 48 & $+0.072$ & [0.057, 0.087] & 47 & 6/6 & -- / 0.031 \\
AAF-only, frozen $-$ fine-tuned MMM+AAF & main & 48 & $+0.011$ & [0.003, 0.018] & 37 & 5/6 & -- / 0.094 \\
AAF-only, frozen $-$ tuned scratch & main & 48 & $+0.068$ & [0.051, 0.080] & 45 & 6/6 & -- / 0.031 \\
\midrule
\multicolumn{8}{l}{\emph{Pretraining versus tuned scratch training}} \\
Frozen $-$ tuned scratch & main & 48 & $+0.050$ & [0.036, 0.062] & 36 & 6/6 & 0.031 / 0.031 \\
Frozen $-$ tuned scratch & all 12 & 96 & $+0.049$ & [0.041, 0.058] & 73 & 12/12 & $<$0.001 / $<$0.001 \\
\quad $B=1$ & main & 24 & $+0.073$ & [0.042, 0.098] & 20 & 6/6 & -- \\
\quad $B=15$ & main & 24 & $+0.028$ & [0.017, 0.039] & 16 & 6/6 & -- \\
\quad $B=1$ & held-out & 24 & $+0.069$ & [0.055, 0.083] & 20 & 6/6 & -- \\
\quad $B=15$ & held-out & 24 & $+0.027$ & [0.008, 0.049] & 17 & 6/6 & -- \\
\quad $B=1$, downstream seed 1 & main & 24 & $+0.067$ & [0.035, 0.099] & 22 & 5/6 & -- / 0.063 \\
\quad $B=1$, mean of seeds 0 and 1 & main & 24 & $+0.070$ & -- & 22 & 5/6 & -- \\
\quad $B=15$, downstream seed 1 & main & 24 & \gSOneFifteen{} & \gSOneFifteenCI{} & 18 & \gSOneFifteenAssets{} & 0.031 / 0.031 \\
\quad $B=15$, mean of seeds 0 and 1 & main & 24 & \gTwoSeedFifteen{} & [0.016, 0.034] & 17 & 6/6 & 0.031 / 0.031 \\
\quad $B\in\{1,15\}$, mean of seeds 0 and 1 & main & 48 & \gTwoSeedAll{} & [0.032, 0.059] & 39 & 6/6 & 0.031 / 0.031 \\
Frozen $-$ frozen random encoder & main & 48 & $+0.075$ & [0.052, 0.091] & 43 & 6/6 & 0.031 / 0.031 \\
\midrule
\multicolumn{8}{l}{\emph{Transfer to held-out and far assets}} \\
Frozen $-$ tuned scratch & held-out & 48 & $+0.048$ & [0.038, 0.060] & 37 & 6/6 & 0.031 / 0.031 \\
Frozen $-$ GBDT & held-out & 48 & $-0.001$ & [$-0.013$, 0.009] & 23 & 3/6 & 1.0 / 1.0 \\
Frozen $-$ logistic regression & held-out & 48 & $-0.005$ & [$-0.015$, 0.005] & 22 & 1/6 & 0.22 / 0.31 \\
Frozen $-$ validation-selected feature model & held-out & 48 & $-0.008$ & [$-0.018$, 0.002] & 20 & 1/6 & 0.22 / 0.22 \\
Frozen $-$ tuned scratch & far & \gFarPairs{} & \gFar{} & \gFarCI{} & \gFarPairWins{} & \gFarAssets{} & \gFarP{} \\
\quad $B=1$ & far & 24 & \gFarBOne{} & \gFarBOneCI{} & 15 & \gFarBOneAssets{} & 0.22 / 0.094 \\
\quad $B=15$ & far & 24 & \gFarBFifteen{} & \gFarBFifteenCI{} & 22 & 6/6 & 0.031 / 0.031 \\
Frozen $-$ GBDT & far & 48 & \farGBDT{} & \farGBDTCI{} & 22 & \farGBDTAssets{} & 0.22 / 0.16 \\
Frozen $-$ logistic regression & far & 48 & \farLR{} & \farLRCI{} & 19 & \farLRAssets{} & 0.22 / 0.16 \\
\midrule
\multicolumn{8}{l}{\emph{Frozen versus fine-tuned adaptation}} \\
Frozen $-$ fine-tuned & main & 48 & $-0.006$ & [$-0.014$, $-0.001$] & 18 & 1/6 & 0.22 / 0.063 \\
Fine-tuned $-$ tuned scratch & main & 48 & $+0.057$ & [0.047, 0.067] & 42 & 6/6 & 0.031 / 0.031 \\
Fine-tuned $-$ frozen, downstream seed 1 & main & 48 & \ftFrozenSOne{} & \ftFrozenSOneCI{} & 32 & 4/6 & 0.69 / 0.56 \\
Fine-tuned $-$ frozen, mean of seeds 0 and 1 & main & 48 & \ftFrozenTwo{} & \ftFrozenTwoCI{} & 31 & \ftFrozenTwoAssets{} & 0.22 / 0.16 \\
Fine-tuned $-$ frozen & held-out & 48 & \ftHeldFrozen{} & \ftHeldFrozenCI{} & 30 & \ftHeldFrozenAssets{} & 0.22 / 0.16 \\
Fine-tuned $-$ GBDT & held-out & 48 & \ftHeldGBDT{} & \ftHeldGBDTCI{} & 29 & \ftHeldGBDTAssets{} & 0.69 / 0.31 \\
Fine-tuned $-$ logistic regression & held-out & 48 & \ftHeldLR{} & \ftHeldLRCI{} & 27 & \ftHeldLRAssets{} & 0.69 / 1.00 \\
Fine-tuned $-$ tuned scratch & held-out & 48 & \ftHeldScratch{} & \ftHeldScratchCI{} & 44 & \ftHeldScratchAssets{} & 0.031 / 0.031 \\
\bottomrule
\end{tabular}}
\end{table}

\begin{table}[h]
\caption{Mean $\Delta$ by task and budget ($B=1$ / $B=15$; six pairs per cell) for the comparisons against tuned
scratch, fine-tuning and the frozen random encoder (MMM+AAF, frozen).}
\label{tab:app-task-budget-neural}
\centering
\small
\appfitbox{%
\begin{tabular}{lcccc}
\toprule
\textbf{Task} & \textbf{Frozen $-$ scratch, main} & \textbf{Frozen $-$ scratch, held-out} & \textbf{Frozen $-$ fine-tuned} & \textbf{Frozen $-$ random encoder} \\
\midrule
Message frequency & $+0.066$ / $-0.003$ & $+0.038$ / $+0.005$ & $-0.007$ / $-0.013$ & $+0.061$ / $+0.076$ \\
Mid-price & $+0.138$ / $-0.001$ & $+0.133$ / $+0.018$ & $-0.010$ / $-0.013$ & $+0.140$ / $+0.118$ \\
OFI & $+0.046$ / $+0.046$ & $+0.086$ / $+0.042$ & $+0.001$ / $+0.012$ & $+0.031$ / $+0.043$ \\
Spread crossing & $+0.041$ / $+0.070$ & $+0.020$ / $+0.044$ & $-0.033$ / $+0.012$ & $+0.036$ / $+0.098$ \\
\bottomrule
\end{tabular}}
\end{table}

\begin{table}[h]
\caption{Mean $\Delta$ against GBDT by task and budget ($B=1$ / $B=15$; six pairs per cell).}
\label{tab:app-task-budget-gbdt}
\centering
\small
\appfitbox{%
\begin{tabular}{lccc}
\toprule
\textbf{Task} & \textbf{Frozen $-$ GBDT, main} & \textbf{Frozen $-$ GBDT, held-out} & \textbf{Fine-tuned $-$ GBDT, main} \\
\midrule
Message frequency & $+0.007$ / $-0.011$ & $-0.016$ / $-0.013$ & $+0.014$ / $+0.001$ \\
Mid-price & $+0.017$ / $+0.007$ & $+0.018$ / $+0.014$ & $+0.027$ / $+0.021$ \\
OFI & $-0.011$ / $+0.015$ & $-0.009$ / $-0.004$ & $-0.012$ / $+0.004$ \\
Spread crossing & $+0.008$ / $+0.026$ & $-0.015$ / $+0.021$ & $+0.040$ / $+0.014$ \\
\bottomrule
\end{tabular}}
\end{table}

\begin{table}[h]
\caption{Frozen AAF-only encoder by task (12 pairs, both budgets) and by budget (24 pairs). Mean $\Delta$ [95\% CI where
reported] (asset wins). MMM+AAF is frozen.}
\label{tab:app-aafonly}
\centering
\small
\appfitbox{%
\begin{tabular}{llll}
\toprule
\textbf{Slice} & \textbf{AAF-only $-$ MMM+AAF} & \textbf{AAF-only $-$ GBDT} & \textbf{AAF-only $-$ logistic regression} \\
\midrule
Message frequency & $+0.019$ [0.006, 0.034] (5/6) & $+0.017$ (5/6) & $+0.012$ [0.000, 0.025] (5/6) \\
Mid-price & $+0.025$ [0.020, 0.032] (6/6) & $+0.037$ (6/6) & $+0.036$ (6/6) \\
OFI & $+0.008$ [0.002, 0.013] (6/6) & $+0.010$ [$-0.001$, 0.022] (5/6) & $+0.012$ (5/6) \\
Spread crossing & $+0.017$ [0.005, 0.033] (5/6) & $+0.034$ (6/6) & $+0.024$ (6/6) \\
$B=1$ & $+0.023$ [0.015, 0.030] (6/6) & $+0.028$ (6/6) & $+0.018$ (5/6) \\
$B=15$ & $+0.012$ [0.006, 0.017] (5/6) & $+0.021$ (6/6) & $+0.024$ (6/6) \\
\bottomrule
\end{tabular}}
\end{table}

With its pooler and layer mix retrained on the labels (control (iii)), MMM+AAF scores 0.412 / 0.437 on message
frequency, 0.598 / 0.633 on mid-price, 0.336 / 0.383 on OFI and 0.364 / 0.419 on spread crossing ($B=1$ / $B=15$; mean
0.448). The other arms of the attribution are in Table~\ref{tab:results}.

\begin{table}[h]
\caption{AAF gain $g$ and its decomposition per task and budget (six pairs per
cell): $\Delta_{\mathrm{mmm}}$ = MMM-only with retrained pooler $-$ MMM-only frozen; $\Delta_{\mathrm{rep}}$ = MMM+AAF
$-$ MMM-only, both with retrained pooler; $\Delta_{\mathrm{pre}}$ = MMM+AAF frozen $-$ MMM+AAF with retrained pooler.
$g$ = frozen MMM+AAF $-$ frozen MMM-only; within a cell the three terms sum to $g$. Mean $\Delta$ [95\% CI] (asset wins).}
\label{tab:app-attr-decomp}
\centering
\small
\appfitbox{%
\begin{tabular}{lrllll}
\toprule
\textbf{Task} & $\mathbf{B}$ & $g$ & $\Delta_{\mathrm{mmm}}$ & $\Delta_{\mathrm{rep}}$ & $\Delta_{\mathrm{pre}}$ \\
\midrule
Message frequency & 1 & $+0.034$ [0.008, 0.057] (5/6) & $+0.004$ [0.001, 0.007] (5/6) & $+0.036$ [0.015, 0.060] (5/6) & $-0.006$ [$-0.015$, 0.003] (1/6) \\
Message frequency & 15 & $+0.022$ [0.006, 0.040] (5/6) & $+0.006$ [$-0.006$, 0.021] (4/6) & $+0.020$ [$-0.000$, 0.038] (5/6) & $-0.004$ [$-0.017$, 0.012] (1/6) \\
Mid-price & 1 & $+0.112$ [0.070, 0.149] (6/6) & $+0.007$ [$-0.005$, 0.023] (5/6) & $+0.110$ [0.075, 0.142] (6/6) & $-0.006$ [$-0.011$, $-0.002$] (1/6) \\
Mid-price & 15 & $+0.105$ [0.077, 0.133] (6/6) & $+0.097$ [0.060, 0.131] (6/6) & $+0.018$ [0.007, 0.033] (6/6) & $-0.009$ [$-0.013$, $-0.006$] (0/6) \\
OFI & 1 & $+0.047$ [0.027, 0.071] (6/6) & $-0.001$ [$-0.003$, 0.002] (2/6) & $+0.039$ [0.020, 0.059] (6/6) & $+0.008$ [$-0.004$, 0.020] (5/6) \\
OFI & 15 & $+0.037$ [0.009, 0.066] (5/6) & $+0.010$ [0.001, 0.026] (5/6) & $+0.025$ [0.006, 0.051] (6/6) & $+0.002$ [$-0.008$, 0.011] (4/6) \\
Spread crossing & 1 & $+0.023$ [$-0.022$, 0.070] (4/6) & $+0.013$ [$-0.003$, 0.037] (4/6) & $+0.014$ [$-0.009$, 0.039] (4/6) & $-0.003$ [$-0.035$, 0.028] (3/6) \\
Spread crossing & 15 & $+0.061$ [0.040, 0.090] (6/6) & $+0.011$ [0.005, 0.020] (6/6) & $+0.049$ [0.028, 0.077] (6/6) & $+0.000$ [$-0.006$, 0.006] (4/6) \\
\midrule
All cells & & $+0.055$ [0.040, 0.069] (6/6) & $+0.018$ [0.011, 0.026] (6/6) & $+0.039$ [0.033, 0.046] (6/6) & $-0.002$ [$-0.007$, 0.003] (3/6) \\
\bottomrule
\end{tabular}}
\end{table}

\begin{table}[h]
\caption{Frozen MMM+AAF minus frozen MMM-only per task (both budgets, 12 pairs per row). The mid-price interval lies
above the intervals of the other three tasks.}
\label{tab:app-gain-task}
\centering
\small
\appfitbox{%
\begin{tabular}{lrrrll}
\toprule
\textbf{Task} & \textbf{Mean $\Delta$} & \textbf{Pair wins} & \textbf{Asset wins} & \textbf{Wilcoxon $p$} & \textbf{95\% CI} \\
\midrule
Message frequency & $+0.028$ & 10/12 & 5/6 & 0.063 & [0.007, 0.046] \\
Mid-price & $+0.108$ & 12/12 & 6/6 & 0.031 & [0.076, 0.133] \\
OFI & $+0.042$ & 11/12 & 6/6 & 0.031 & [0.029, 0.056] \\
Spread crossing & $+0.042$ & 10/12 & 5/6 & 0.063 & [0.019, 0.065] \\
\bottomrule
\end{tabular}}
\end{table}

\begin{table}[h]
\caption{Held-out assets: absolute Macro-F1 ($B=1$ / $B=15$; mean over the six held-out assets). AAF-only,
MMM-only, DeepLOB and TABL were evaluated on the main assets only.}
\label{tab:app-heldout-ladder}
\centering
\small
\appfitbox{%
\begin{tabular}{lcccc}
\toprule
\textbf{Arm} & \textbf{Msg.\ freq.} & \textbf{Mid-price} & \textbf{OFI} & \textbf{Spread cross.} \\
\midrule
Tuned scratch & 0.358 / 0.433 & 0.476 / 0.614 & 0.263 / 0.341 & 0.321 / 0.364 \\
GBDT, 28 features & 0.412 / 0.450 & 0.591 / 0.618 & 0.358 / 0.387 & 0.355 / 0.387 \\
Logistic regression, 28 features & 0.425 / 0.438 & 0.600 / 0.604 & 0.375 / 0.383 & 0.378 / 0.392 \\
MMM+AAF, frozen & 0.396 / 0.437 & 0.609 / 0.632 & 0.349 / 0.383 & 0.340 / 0.408 \\
MMM+AAF, fine-tuned & 0.409 / 0.440 & 0.614 / 0.648 & 0.331 / 0.379 & 0.380 / 0.414 \\
\bottomrule
\end{tabular}}
\end{table}

\rev{\paragraph{Held-out fine-tuning.} Fine-tuning on the held-out assets uses the recipe selected on the main sweep assets (Appendix~\ref{app:protocol}), $B\in\{1,15\}$, seed 0 (\ftHeldRuns{} runs). Its paired comparisons with the frozen head, the feature models and tuned scratch training are in Table~\ref{tab:app-paired}; \ftHeldCollapsed{} runs collapsed and are kept.}

\begin{table}[h]
\caption{Run quality ($B\in\{1,15\}$, 48 runs per arm). Above uniform: runs whose Macro-F1 exceeds that of a uniform
random guess on their own test labels. Collapsed: one class takes at least 90\% of the test predictions, or Macro-F1 is within 0.02 of the best constant prediction. ``--'': not computed.}
\label{tab:app-run-quality}
\centering
\small
\appfitbox{%
\begin{tabular}{llrrr}
\toprule
\textbf{Assets} & \textbf{Arm} & \textbf{Above uniform} & \textbf{Above uniform $+0.02$} & \textbf{Collapsed} \\
\midrule
main & Logistic regression & 47 & 42 & 0 \\
main & GBDT & 48 & 43 & 0 \\
main & Fine-tuned MMM+AAF & 45 & 41 & 0 \\
main & Frozen MMM+AAF & 43 & 41 & 0 \\
main & Frozen AAF-only & 47 & 46 & 0 \\
main & MMM+AAF, pooler retrained & 44 & -- & 0 \\
main & MMM-only, pooler retrained & 37 & -- & 1 \\
main & MMM-only, frozen & 31 & -- & 1 \\
main & TABL & 36 & 25 & 2 \\
main & DeepLOB & 34 & 24 & 4 \\
main & Tuned scratch & 32 & 24 & 0 \\
main & Frozen random encoder & 25 & 18 & 2 \\
held-out & Logistic regression & 48 & 48 & 0 \\
held-out & GBDT & 48 & 45 & 0 \\
held-out & Frozen MMM+AAF & 45 & 41 & 1 \\
held-out & Tuned scratch & 31 & 26 & 2 \\
held-out & Fine-tuned MMM+AAF & 46 & 44 & \ftHeldCollapsed{} \\
far & Logistic regression & 42 & 38 & 0 \\
far & GBDT & 44 & 40 & 0 \\
far & Frozen MMM+AAF & 34 & 33 & \farCollapsedFrozen{} \\
far & Tuned scratch & 19 & 12 & \farCollapsedScratch{} \\
\bottomrule
\end{tabular}}
\end{table}

\begin{table}[h]
\caption{Held-out assets, per asset: Macro-F1 averaged over the four tasks ($B=1$ / $B=15$). Frozen MMM+AAF is above
tuned scratch on every held-out asset at both budgets except NVDA at $B=15$ (tie).}
\label{tab:app-heldout-asset}
\centering
\small
\appfitbox{%
\begin{tabular}{lcccc}
\toprule
\textbf{Asset} & \textbf{Frozen MMM+AAF} & \textbf{Tuned scratch} & \textbf{GBDT} & \textbf{Logistic regression} \\
\midrule
INTC & 0.414 / 0.450 & 0.351 / 0.446 & 0.441 / 0.469 & 0.449 / 0.460 \\
META & 0.385 / 0.467 & 0.346 / 0.398 & 0.395 / 0.443 & 0.424 / 0.429 \\
MSFT & 0.413 / 0.473 & 0.323 / 0.435 & 0.419 / 0.451 & 0.437 / 0.450 \\
NFLX & 0.449 / 0.455 & 0.364 / 0.411 & 0.441 / 0.466 & 0.456 / 0.462 \\
NVDA & 0.442 / 0.468 & 0.365 / 0.468 & 0.452 / 0.476 & 0.465 / 0.467 \\
TSLA & 0.440 / 0.479 & 0.379 / 0.469 & 0.429 / 0.458 & 0.435 / 0.455 \\
\bottomrule
\end{tabular}}
\end{table}

\begin{table}[h]
\caption{Frozen MMM+AAF on each held-out asset, per task ($B=1$ / $B=15$).}
\label{tab:app-heldout-asset-task}
\centering
\small
\appfitbox{%
\begin{tabular}{lcccc}
\toprule
\textbf{Asset} & \textbf{Msg.\ freq.} & \textbf{Mid-price} & \textbf{OFI} & \textbf{Spread cross.} \\
\midrule
INTC & 0.325 / 0.418 & 0.613 / 0.635 & 0.336 / 0.348 & 0.381 / 0.399 \\
META & 0.380 / 0.417 & 0.571 / 0.596 & 0.355 / 0.418 & 0.234 / 0.436 \\
MSFT & 0.419 / 0.455 & 0.596 / 0.630 & 0.320 / 0.401 & 0.318 / 0.406 \\
NFLX & 0.410 / 0.437 & 0.601 / 0.627 & 0.371 / 0.369 & 0.412 / 0.387 \\
NVDA & 0.421 / 0.455 & 0.616 / 0.641 & 0.342 / 0.360 & 0.389 / 0.415 \\
TSLA & 0.424 / 0.443 & 0.657 / 0.665 & 0.372 / 0.402 & 0.306 / 0.403 \\
\bottomrule
\end{tabular}}
\end{table}

\FloatBarrier
\subsection{Second downstream seed}
\label{app:seeds-runs}

\rev{On the main assets, the frozen head (MMM+AAF), tuned scratch training and fine-tuning were each trained with a second
downstream seed at $B\in\{1,15\}$ (\seedOneRuns{} runs; Tables~\ref{tab:app-seed}--\ref{tab:app-seed-var}). Rule (2) of
Appendix~\ref{app:checkpoints} reads the $B=1$ gap, rule (3) the $B=15$ gap and fine-tuning.} At $B=1$, per asset, the seed-1 gap is $+0.049$ (AAPL), $+0.061$ (AMD), $+0.105$
(AMZN), $-0.004$ (ASML), $+0.120$ (GOOG) and $+0.072$ (PLTR). ASML's loss comes from one pair, message frequency, where
the frozen seed-1 run collapsed (0.263 against 0.366 for scratch); the other losing pair is OFI on AAPL ($-0.006$). One
frozen (ASML, message frequency) and one scratch seed-1 run (AMZN, message frequency) collapsed; no seed-0 $B=1$ run of
either arm did. Collapsed runs are kept. \rev{Table~\ref{tab:app-seed-var} gives seed 1 minus seed 0 per arm and budget.
Held-out and far assets, the feature models and the objective controls have one downstream seed.}

\begin{table}[h]
\caption{Frozen MMM+AAF minus tuned scratch on the main assets, by downstream seed\rev{ and budget}: mean $\Delta$ [95\% CI],
pair wins, asset wins, Wilcoxon $p$. Overall rows have 24 pairs, per-task rows 6.}
\label{tab:app-seed}
\centering
\small
\setlength{\tabcolsep}{4pt}
\appfitbox{%
\begin{tabular}{lllc}
\toprule
\textbf{Slice} & \textbf{Seed 1} & \textbf{Seed 0} & \textbf{Mean of seeds} \\
\midrule
All tasks & $+0.067$ [0.035, 0.099]; 22/24; 5/6; 0.063 & $+0.073$ [0.042, 0.098]; 20/24; 6/6; 0.031 & $+0.070$ \\
Message frequency & $+0.050$ [$-0.018$, 0.114]; 5/6; 5/6; 0.312 & $+0.066$ [0.039, 0.092]; 6/6; 6/6; 0.031 & $+0.058$ \\
Mid-price & $+0.125$ [0.079, 0.172]; 6/6; 6/6; 0.031 & $+0.138$ [0.084, 0.182]; 6/6; 6/6; 0.031 & $+0.132$ \\
OFI & $+0.035$ [0.007, 0.065]; 5/6; 5/6; 0.063 & $+0.046$ [$-0.006$, 0.089]; 4/6; 4/6; 0.156 & $+0.040$ \\
Spread crossing & $+0.058$ [0.037, 0.084]; 6/6; 6/6; 0.031 & $+0.041$ [$-0.002$, 0.084]; 4/6; 4/6; 0.156 & $+0.050$ \\
\midrule
\multicolumn{4}{l}{\rev{$B=15$}} \\
All tasks & \gSOneFifteen{} \gSOneFifteenCI{}; 18/24; \gSOneFifteenAssets{}; 0.031 & $+0.028$ [0.017, 0.039]; 16/24; 6/6; 0.031 & \gTwoSeedFifteen{} \\
Message frequency & $-0.001$ [$-0.012$, 0.012]; 4/6; 4/6; 1.00 & $-0.003$ [$-0.015$, 0.008]; 2/6; 2/6; 0.56 & $-0.002$ \\
Mid-price & $-0.003$ [$-0.013$, 0.006]; 2/6; 2/6; 0.56 & $-0.001$ [$-0.009$, 0.005]; 3/6; 3/6; 0.56 & $-0.002$ \\
OFI & $+0.036$ [0.015, 0.065]; 6/6; 6/6; 0.031 & $+0.046$ [0.028, 0.071]; 6/6; 6/6; 0.031 & $+0.041$ \\
Spread crossing & $+0.052$ [0.029, 0.077]; 6/6; 6/6; 0.031 & $+0.070$ [0.035, 0.096]; 5/6; 5/6; 0.063 & $+0.061$ \\
\bottomrule
\end{tabular}}
\end{table}

\begin{table}[h]
\caption{\rev{Fine-tuned minus frozen MMM+AAF on the main assets, by downstream seed: mean $\Delta$ [95\% CI], pair wins,
asset wins, Wilcoxon $p$. All cells: 48 pairs; per budget 24; per task 12.}}
\label{tab:app-seed-ft}
\centering
\small
\setlength{\tabcolsep}{4pt}
\appfitbox{%
\begin{tabular}{llll}
\toprule
\textbf{Slice} & \textbf{Seed 1} & \textbf{Seed 0} & \textbf{Mean of seeds} \\
\midrule
All cells & \ftFrozenSOne{} \ftFrozenSOneCI{}; 32/48; 4/6; 0.56 & $+0.006$ [0.001, 0.014]; 30/48; 5/6; 0.063 & \ftFrozenTwo{} \ftFrozenTwoCI{}; 31/48; \ftFrozenTwoAssets{}; 0.16 \\
$B=1$ & $+0.006$ [$-0.009$, 0.021]; 15/24; 3/6; 0.84 & $+0.012$ [0.002, 0.022]; 16/24; 5/6; 0.094 & $+0.009$ [$-0.003$, 0.021]; 17/24; 4/6; 0.31 \\
$B=15$ & $+0.007$ [$-0.001$, 0.012]; 17/24; 5/6; 0.44 & $+0.000$ [$-0.009$, 0.009]; 14/24; 4/6; 0.84 & $+0.003$ [$-0.004$, 0.010]; 14/24; 4/6; 0.56 \\
Message frequency & $+0.027$ [0.008, 0.046]; 10/12; 5/6; 0.063 & $+0.010$ [0.001, 0.020]; 9/12; 6/6; 0.031 & $+0.019$ [0.009, 0.030]; 11/12; 5/6; 0.063 \\
Mid-price & $+0.008$ [0.000, 0.014]; 10/12; 5/6; 0.16 & $+0.012$ [0.004, 0.022]; 10/12; 6/6; 0.031 & $+0.010$ [0.007, 0.013]; 11/12; 6/6; 0.031 \\
OFI & $-0.009$ [$-0.031$, 0.016]; 6/12; 2/6; 0.69 & $-0.006$ [$-0.024$, 0.014]; 4/12; 1/6; 0.44 & $-0.008$ [$-0.026$, 0.014]; 4/12; 2/6; 0.56 \\
Spread crossing & $-0.002$ [$-0.007$, 0.004]; 6/12; 3/6; 0.44 & $+0.010$ [$-0.001$, 0.026]; 7/12; 5/6; 0.22 & $+0.004$ [$-0.003$, 0.013]; 5/12; 4/6; 0.44 \\
\bottomrule
\end{tabular}}
\end{table}

\begin{table}[h]
\caption{\rev{Seed 1 minus seed 0 per run on the main assets, over matched (task, asset) cells. For the $B=1$ rows the
implied per-run seed SD (SD$/\sqrt2$) is about 0.025 (frozen) and 0.033 (scratch).}}
\label{tab:app-seed-var}
\centering
\small
\setlength{\tabcolsep}{4pt}
\appfitbox{%
\begin{tabular}{lrrrrrrl}
\toprule
\textbf{Arm} & $\mathbf{B}$ & \textbf{Cells} & \textbf{Mean} & \textbf{Median} & \textbf{SD} & \textbf{Largest $|\Delta|$} & \textbf{Macro-F1, seed 0 / 1} \\
\midrule
Frozen MMM+AAF & 1 & 24 & $+0.003$ & $+0.001$ & 0.036 & 0.119 & 0.426 / 0.429 \\
Tuned scratch & 1 & 24 & $+0.008$ & $+0.009$ & 0.046 & 0.110 & 0.353 / 0.362 \\
Frozen MMM+AAF & 15 & 24 & $-0.000$ & $+0.000$ & 0.011 & 0.033 & 0.465 / 0.465 \\
Tuned scratch & 15 & 24 & $+0.006$ & $+0.004$ & 0.020 & 0.052 & 0.437 / 0.444 \\
Fine-tuned MMM+AAF & 1 & 24 & $-0.004$ & $+0.004$ & 0.024 & 0.064 & 0.438 / 0.434 \\
Fine-tuned MMM+AAF & 15 & 24 & $+0.006$ & $+0.008$ & 0.015 & 0.042 & 0.466 / 0.471 \\
\bottomrule
\end{tabular}}
\end{table}

\FloatBarrier
\subsection{Far transfer: other sectors, six months later}
\label{app:far}

\rev{\paragraph{Assets and days.} The six far assets come from sectors not represented among the twelve main and held-out
assets (Table~\ref{tab:app-far-data}). Their messages come from the same Nasdaq Level-3 feed and pass through the same
preprocessing and 667-token vocabulary (Appendix~\ref{sec:pre-processing-details}); none was used in pretraining. The
budget rules of Section~\ref{subsec:data} apply to the assets' own days. $B=1$ trains on 2026-06-30 and $B=15$ on the 15
trading days from 2026-06-09 to 2026-06-30. Validation uses the first $V(B)$ trading days from 2026-07-01 (2026-07-01
for $B=1$; 2026-07-01, 2026-07-02 and 2026-07-06 for $B=15$). The test period is the ten trading days 2026-08-03 to
2026-08-14, about six months after $\mathcal{T}_{\mathrm{test}}$. Unlike the main split, about four weeks
(2026-07-07 to 2026-07-31) separate validation from testing; these days are not used. Task definitions are unchanged.
As for all assets, the feed contains only the orders on Nasdaq's own book, not the consolidated market; five of the six
far assets (all except MRNA) are listed on another exchange.

\paragraph{Arms and statistics.} The frozen primary MMM+AAF encoder and tuned scratch training use the learning rates
selected on the main sweep assets (Appendix~\ref{app:protocol}), not re-selected for these assets. Gradient-boosted
trees and logistic regression on the 28 features are selected per cell by validation log loss, as in
Appendix~\ref{app:model-details-baselines}. Four tasks, $B\in\{1,15\}$ and downstream seed 0 give 48 cells per arm.
Statistics follow Appendix~\ref{app:full-results}; the reading rule is rule (3a) of Appendix~\ref{app:checkpoints},
fixed before any far-asset run. Comparisons use \gFarPairs{} complete pairs.

\paragraph{Result.} Frozen LOBRE gains over tuned scratch training on the far assets (rule (3a): positive). The gain comes from message frequency and mid-price; on order-flow imbalance and spread crossing it is level. Frozen LOBRE \farGBDTverb{} gradient-boosted trees and \farLRverb{} logistic regression. It is above a uniform guess in 34 of 48 runs, against 42 and 44 for the feature models; on spread crossing at $B=1$ it is below a uniform guess, with three of six runs collapsed.
Table~\ref{tab:app-far-paired} gives the paired comparisons, Table~\ref{tab:app-far-abs} absolute scores by task and
budget, and Table~\ref{tab:app-far-asset} per-asset scores. Collapsed runs: \farCollapsedFrozen{} frozen,
\farCollapsedScratch{} scratch, \farCollapsedFeat{} feature models; all are kept.}

\begin{table}[h]
\caption{\rev{Far assets. Messages after the preprocessing of Appendix~\ref{sec:pre-processing-details}. Test: 2026-08-03
to 2026-08-14 (ten trading days). Training observations: valid non-overlapping 512-message windows in the $B=15$ days,
before class balancing; the same for all four tasks except SCHW mid-price (12,203).}}
\label{tab:app-far-data}
\centering
\small
\appfitbox{%
\begin{tabular}{llrrr}
\toprule
\textbf{Asset} & \textbf{Sector} & \textbf{Median/day, test (M)} & \textbf{Test obs.} & \textbf{Train obs., $B=15$} \\
\midrule
COP & Energy & 0.42 & 8{,}865 & 16{,}875 \\
MRK & Pharmaceuticals & 0.22 & 4{,}659 & 9{,}673 \\
MRNA & Biotechnology & 0.18 & 3{,}464 & 6{,}888 \\
NEM & Mining & 0.40 & 8{,}444 & 6{,}903 \\
PG & Consumer staples & 0.28 & 5{,}686 & 12{,}566 \\
SCHW & Financials & 0.17 & 3{,}338 & 12{,}496 \\
\bottomrule
\end{tabular}}
\end{table}

\begin{table}[h]
\caption{\rev{Far assets: paired comparisons (first arm minus second). Pairs: matched (task, budget, asset) cells.
Intervals: 95\% bootstrap, 2,000 resamples over assets and test days. Sign / Wilcoxon $p$: two-sided over the six assets
(smallest attainable 0.031). Reading: rule (3a) of Appendix~\ref{app:checkpoints}.}}
\label{tab:app-far-paired}
\centering
\scriptsize
\setlength{\tabcolsep}{3pt}
\appfitbox{%
\begin{tabular}{lrrlrrll}
\toprule
\textbf{Comparison} & \textbf{Pairs} & \textbf{Mean $\Delta$} & \textbf{95\% CI} & \textbf{Pair wins} & \textbf{Asset wins} & \textbf{Sign / Wilc.\ $p$} & \textbf{Reading} \\
\midrule
Frozen $-$ tuned scratch, all cells & \gFarPairs{} & \gFar{} & \gFarCI{} & \gFarPairWins{} & \gFarAssets{} & \gFarP{} & positive \\
\quad $B=1$ & 24 & \gFarBOne{} & \gFarBOneCI{} & 15 & \gFarBOneAssets{} & 0.22 / 0.094 & positive \\
\quad $B=15$ & 24 & \gFarBFifteen{} & \gFarBFifteenCI{} & 22 & 6/6 & 0.031 / 0.031 & -- \\
\quad Message frequency & 12 & $+0.074$ & [0.053, 0.097] & 11 & 6/6 & 0.031 / 0.031 & -- \\
\quad Mid-price & 12 & $+0.089$ & [0.062, 0.127] & 11 & 6/6 & 0.031 / 0.031 & -- \\
\quad OFI & 12 & $+0.027$ & [$-0.007$, 0.061] & 9 & 5/6 & 0.22 / 0.16 & -- \\
\quad Spread crossing & 12 & $+0.008$ & [$-0.027$, 0.047] & 6 & 2/6 & 0.69 / 1.0 & -- \\
\midrule
Frozen $-$ GBDT & 48 & \farGBDT{} & \farGBDTCI{} & 22 & \farGBDTAssets{} & 0.22 / 0.16 & level \\
Frozen $-$ logistic regression & 48 & \farLR{} & \farLRCI{} & 19 & \farLRAssets{} & 0.22 / 0.16 & negative \\
\bottomrule
\end{tabular}}
\end{table}

\begin{table}[h]
\caption{\rev{Far assets: Macro-F1 (mean over the six far assets), $B=1$ / $B=15$, seed 0, ten test days. Uniform:
Macro-F1 of a uniform random guess on the test labels. Mean: over all 48 runs.}}
\label{tab:app-far-abs}
\centering
\small
\setlength{\tabcolsep}{3pt}
\appfitbox{%
\begin{tabular}{lccccc}
\toprule
\textbf{Arm} & \textbf{Msg.\ freq.} & \textbf{Mid-price} & \textbf{OFI} & \textbf{Spread cross.} & \textbf{Mean} \\
\midrule
Uniform guess & 0.333 & 0.500 & 0.329 & 0.310 & -- \\
Tuned scratch & 0.257 / 0.371 & 0.461 / 0.468 & 0.307 / 0.302 & 0.318 / 0.313 & 0.350 \\
GBDT, 28 features & 0.369 / 0.423 & 0.534 / 0.571 & 0.344 / 0.363 & 0.334 / 0.370 & 0.414 \\
Logistic regr., 28 features & 0.359 / 0.415 & 0.542 / 0.572 & 0.350 / 0.370 & 0.338 / 0.390 & 0.417 \\
MMM+AAF, frozen & 0.366 / 0.409 & 0.522 / 0.585 & 0.310 / 0.353 & 0.275 / 0.373 & 0.399 \\
\bottomrule
\end{tabular}}
\end{table}

\begin{table}[h]
\caption{\rev{Far assets, per asset: Macro-F1 averaged over the four tasks ($B=1$ / $B=15$).}}
\label{tab:app-far-asset}
\centering
\small
\appfitbox{%
\begin{tabular}{lcccc}
\toprule
\textbf{Asset} & \textbf{Frozen MMM+AAF} & \textbf{Tuned scratch} & \textbf{GBDT} & \textbf{Logistic regression} \\
\midrule
COP & 0.357 / 0.443 & 0.340 / 0.398 & 0.405 / 0.446 & 0.408 / 0.451 \\
MRK & 0.394 / 0.429 & 0.310 / 0.360 & 0.407 / 0.442 & 0.420 / 0.446 \\
MRNA & 0.437 / 0.447 & 0.378 / 0.378 & 0.410 / 0.431 & 0.410 / 0.426 \\
NEM & 0.312 / 0.410 & 0.328 / 0.346 & 0.374 / 0.407 & 0.368 / 0.424 \\
PG & 0.358 / 0.421 & 0.347 / 0.372 & 0.398 / 0.433 & 0.408 / 0.442 \\
SCHW & 0.353 / 0.430 & 0.314 / 0.328 & 0.380 / 0.433 & 0.371 / 0.433 \\
\bottomrule
\end{tabular}}
\end{table}

\FloatBarrier
\subsection{Gains on test windows with atypical market conditions}
\label{app:conditions}

This analysis uses only the existing runs (downstream seed 0, $B\in\{1,15\}$): frozen MMM+AAF, tuned scratch training and the two feature models on all twelve assets, and fine-tuned MMM+AAF and frozen AAF-only on the main assets. Nothing was trained or selected for it, and it is descriptive and post hoc with respect to the experiments. The statistics, strata, comparisons and reading rules below were written down before any stratified gain was computed. That plan was not placed under version control beforehand, but the analysis job recorded its hash. Every test prediction was matched to its input window (none unmatched), and window statistics were recomputed from the preprocessed day files the models read.

\paragraph{Strata.} For each test window (512 messages, input only) we compute realized volatility (square root of the sum of squared log mid-price changes), message rate (messages per second) and mean spread. The reference distribution of each asset is all stride-512 windows of its last 15 training days, the largest label budget any downstream model saw. A window is in the volatility, rate or spread stratum if it lies in the top decile of that reference on that statistic, and \emph{atypical} if it is in any of the three. A cell (task, budget, asset) enters a contrast only if both the stratum and its complement hold at least 50 test windows. For each cell we compute each arm's Macro-F1 on the stratum's windows, the gain (first arm minus second), and $\Delta$ = gain on atypical windows minus gain on the rest, with a 95\% bootstrap interval (2,000 resamples over assets and shared test days, the same resample weights for both strata). Reading rules: \emph{holds} if the interval of the atypical-window gain is above zero; \emph{larger} or \emph{smaller} if the interval of $\Delta$ is above or below zero; otherwise no detectable difference. We report every stratum, without multiplicity correction.

\begin{table}[h]
\caption{Share of test windows in the top decile of the asset's own last 15 training days (0.10 if the test period resembled those days). Mean and range over the twelve assets. On all twelve assets, the median test window also has a higher message rate (1.03 to 2.47 times) and higher realized volatility than the median reference window.}
\label{tab:app-cond-shares}
\centering\small
\appfitbox{%
\begin{tabular}{lcc}
\toprule
\textbf{Stratum} & \textbf{Mean share} & \textbf{Range (asset)} \\
\midrule
Realized volatility & 0.205 & 0.06 (INTC) -- 0.37 (META) \\
Message rate & 0.202 & 0.07 (META) -- 0.41 (AMZN) \\
Mean spread & 0.238 & 0.06 (PLTR) -- 0.64 (ASML) \\
Atypical (any of the three) & 0.418 & 0.25 (INTC) -- 0.70 (ASML) \\
\bottomrule
\end{tabular}}
\end{table}

\begin{table}[h]
\caption{Frozen MMM+AAF minus tuned scratch training, twelve assets, 96 cells: gain on the stratum's windows [95\% CI], asset wins, gain on the other windows, and the difference $\Delta$ [95\% CI]. Asset-level Wilcoxon $p<0.001$ for every atypical-window gain.}
\label{tab:app-cond-primary}
\centering\small
\appfitbox{%
\begin{tabular}{llcllp{3.2cm}}
\toprule
\textbf{Stratum} & \textbf{Gain, stratum} & \textbf{Assets} & \textbf{Gain, rest} & \textbf{$\Delta$} & \textbf{Reading} \\
\midrule
Atypical (any) & $+0.051$ [0.041, 0.063] & 12/12 & $+0.050$ & $+0.002$ [$-0.006$, 0.010] & holds; no detectable difference \\
Volatility & $+0.056$ [0.043, 0.070] & 12/12 & $+0.048$ & $+0.008$ [$-0.003$, 0.019] & holds; no detectable difference \\
Message rate & $+0.047$ [0.034, 0.061] & 11/12 & $+0.051$ & $-0.004$ [$-0.012$, 0.005] & holds; no detectable difference \\
Spread & $+0.057$ [0.045, 0.071] & 12/12 & $+0.048$ & $+0.009$ [0.000, 0.019] & holds; larger (lower bound at 0.000) \\
\bottomrule
\end{tabular}}
\end{table}

Excluding collapsed runs (93 cells) leaves every reading unchanged (atypical: $+0.050$, CI [0.039, 0.062]; $\Delta=+0.002$, CI [$-0.006$, 0.011]). Neither arm degrades on atypical windows: the frozen encoder averages 0.445 on them and 0.440 elsewhere, scratch training 0.393 and 0.390. By quintile of each statistic, the gain is between $+0.041$ and $+0.058$ with intervals above zero in every quintile; it rises weakly with volatility ($+0.041$ to $+0.054$) and spread ($+0.047$ to $+0.054$) and falls weakly with message rate ($+0.058$ to $+0.048$). Label shares are close between strata except for message frequency, where atypical windows have fewer ``faster'' labels (0.250 vs 0.319); both arms are scored on the same windows. Because the spread reading sits at the interval boundary and no multiplicity correction is applied, we do not claim that the gain is larger in atypical conditions.

\begin{table}[h]
\caption{Frozen MMM+AAF minus the feature models, twelve assets (secondary comparison). Columns as in Table~\ref{tab:app-cond-primary}; asset wins of $\Delta$ in parentheses where reported.}
\label{tab:app-cond-features}
\centering\small
\appfitbox{%
\begin{tabular}{lllllp{3.0cm}}
\toprule
\textbf{Comparison} & \textbf{Stratum} & \textbf{Gain, stratum} & \textbf{Gain, rest} & \textbf{$\Delta$} & \textbf{Reading} \\
\midrule
$-$ logistic regression & Atypical (any) & $+0.005$ [$-0.003$, 0.013] & $-0.004$ & $+0.009$ [0.002, 0.017] (9/12) & not shown; larger \\
 & Volatility & $+0.007$ [$-0.005$, 0.019] & $-0.001$ & $+0.008$ [$-0.002$, 0.020] & not shown; no detectable difference \\
 & Message rate & $+0.013$ [0.004, 0.024] & $-0.002$ & $+0.015$ [0.007, 0.026] (11/12) & holds; larger \\
 & Spread & $+0.009$ [0.002, 0.016] & $-0.003$ & $+0.012$ [0.005, 0.020] (10/12) & holds; larger \\
$-$ gradient-boosted trees & Atypical (any) & $+0.006$ [$-0.002$, 0.012] & $+0.001$ & $+0.005$ [$-0.001$, 0.012] & not shown; no detectable difference \\
 & Vol.\ / rate / spread & $+0.005$ / $+0.008$ / $+0.007$ & $+0.002$ / $+0.002$ / $+0.001$ & all intervals include 0 & not shown (spread: holds); no detectable difference \\
\bottomrule
\end{tabular}}
\end{table}

``Not shown'': the interval of the atypical-window gain includes zero. Logistic regression falls from 0.443 to 0.423 on high-rate windows and from 0.446 to 0.430 on wide-spread windows, the frozen encoder from 0.442 to 0.437 and from 0.444 to 0.439; gradient-boosted trees fall less (0.439 to 0.429 on high-rate windows).

\paragraph{Exploratory.} Main-asset frozen AAF-only minus gradient-boosted trees: larger on atypical windows ($+0.032$, CI [0.025, 0.037], vs $+0.020$; $\Delta=+0.012$, CI [0.007, 0.016]) and on each single statistic. Frozen MMM+AAF minus scratch is larger on the volatility and spread strata on the main assets ($\Delta=+0.022$, CI [0.008, 0.035]; $+0.017$, CI [0.005, 0.029]) and slightly smaller on the rate stratum on the held-out assets ($-0.008$, CI [$-0.017$, $-0.000$]); fine-tuned minus scratch holds with no detectable difference. In the last 30 minutes of the trading day, the frozen encoder's margin over gradient-boosted trees is smaller ($\Delta=-0.010$, CI [$-0.017$, $-0.002$]), as is AAF-only's ($-0.017$, CI [$-0.034$, $-0.002$]); in the first 30 minutes, its margin over logistic regression is larger ($+0.012$, CI [0.004, 0.021]). Windows beyond the reference maximum are too few to read (16 cells reach 50 windows; frozen minus scratch $+0.059$, CI [$-0.019$, 0.119]). Across the 120 test asset-days, a day's share of atypical windows is not associated with its frozen-minus-scratch gain (Spearman $-0.09$).

\paragraph{Caveats.} The strata are windows unusual for an asset relative to its own last 15 training days, defined by three simple statistics; they are not market regimes. All results use one downstream seed and the primary checkpoint, from one ten-day test period in which atypical windows cluster in time (the bootstrap over test days accounts for part of this). For the main assets, pretraining saw all training days, so ``atypical'' is relative to data the encoder saw in pretraining; the held-out assets were never seen.

\FloatBarrier
\subsection{Submitted protocol, re-scored}
\label{app:submitted}

We re-scored all 625 downstream runs of the submitted version with the revision's metric code (four tasks, 12 assets,
$B\in\{1,3,5,8,10,15\}$; frozen and unfrozen MMM+AAF, random initialization, the submitted MMM-only checkpoint, DeepLOB
and TABL). The submitted frozen results reproduce (Table~\ref{tab:app-v3-repro}); the submitted comparators were
undertuned under the shared schedule of Appendix~\ref{sec:training-details}, and many of their runs collapsed to a single
class (Tables~\ref{tab:app-v3-collapse} and~\ref{tab:app-v3-hist}). Two caveats apply. First, 36 of the 48 duplicated
message-frequency cells used a different label threshold; the re-scoring keeps one copy per cell, which explains the
small differences from the submitted numbers. Second, the raw files were moved after the submission, and their byte
identity with the historical inputs cannot be verified.

\begin{table}[h]
\caption{Reproduction of the submitted headline numbers (frozen MMM+AAF versus random initialization, $B\in\{1,3,8,15\}$).}
\label{tab:app-v3-repro}
\centering
\small
\appfitbox{%
\begin{tabular}{ll}
\toprule
\textbf{Submitted version} & \textbf{Re-scored} \\
\midrule
90 of 96 configurations & 89/96 pairs (main), 88/96 (held-out); 12/12 assets \\
Mean gain 0.092 (main) / 0.097 (held-out) & $+0.089$ [0.068, 0.112] / $+0.096$ [0.076, 0.118]; pooled $+0.093$ \\
Average gain 0.093 at $B=15$ & $+0.093$ \\
\bottomrule
\end{tabular}}
\end{table}

\begin{table}[h]
\caption{Paired comparisons on the submitted runs, re-scored ($B\in\{1,3,8,15\}$ unless noted).}
\label{tab:app-v3-paired}
\centering
\small
\appfitbox{%
\begin{tabular}{llrrrrl}
\toprule
\textbf{First arm $-$ second arm} & \textbf{Assets} & \textbf{Pairs} & \textbf{Mean $\Delta$} & \textbf{Pair wins} & \textbf{Asset wins} & \textbf{95\% CI} \\
\midrule
Frozen $-$ random init & main & 96 & $+0.089$ & 89 & 6/6 & [0.068, 0.112] \\
Frozen $-$ random init & held-out & 96 & $+0.096$ & 88 & 6/6 & [0.076, 0.118] \\
Frozen $-$ unfrozen & main & 96 & $+0.041$ & 67 & 5/6 & [0.019, 0.060] \\
Frozen $-$ unfrozen, collapsed runs excluded & main & 86 & $+0.025$ & 58 & 5/6 & [0.013, 0.037] \\
Frozen $-$ submitted MMM-only (mid-price, $B\in\{1,3\}$) & main & 12 & $+0.125$ & -- & 6/6 & [0.090, 0.163] \\
Frozen $-$ DeepLOB ($B\in\{1,15\}$) & main & 48 & $+0.142$ & -- & 6/6 & [0.123, 0.179] \\
Frozen $-$ TABL ($B\in\{1,15\}$) & main & 48 & $+0.055$ & -- & 6/6 & [0.048, 0.071] \\
\bottomrule
\end{tabular}}
\end{table}

The submitted frozen-over-unfrozen margin ($+0.041$; 5/6 assets, Wilcoxon $p=0.063$) falls to $+0.025$ without collapsed
unfrozen runs, and under the revised protocol tuned fine-tuning is $0.006$ above the frozen head
(Section~\ref{subsec:frozen}). The submitted MMM-only comparison ($+0.125$ on mid-price at $B\in\{1,3\}$) used a checkpoint
that was not schedule-matched (Appendix~\ref{app:checkpoints}); against the matched MMM-only checkpoint, the mid-price gain
is $+0.112$ at $B=1$ and $+0.105$ at $B=15$.

\begin{table}[h]
\caption{Submitted runs, re-scored: collapse and above-chance counts ($B\in\{1,3,8,15\}$; DeepLOB and TABL: $B\in\{1,15\}$). Above chance: above the
uniform-guess Macro-F1 on the run's own test labels. The submitted MMM-only arm ran on mid-price only, so its mean is not
comparable with the four-task means.}
\label{tab:app-v3-collapse}
\centering
\small
\appfitbox{%
\begin{tabular}{llrrrr}
\toprule
\textbf{Arm} & \textbf{Assets} & \textbf{Runs} & \textbf{Mean Macro-F1} & \textbf{Collapsed} & \textbf{Above chance} \\
\midrule
Frozen MMM+AAF & main & 123 & 0.443 & 0 & 116 \\
Frozen MMM+AAF & held-out & 100 & 0.440 & 2 & 88 \\
Unfrozen MMM+AAF & main & 96 & 0.407 & 10 & 69 \\
Random init & main & 96 & 0.358 & 24 & 49 \\
Random init & held-out & 96 & 0.346 & 35 & 40 \\
TABL & main & 48 & 0.390 & 2 & 40 \\
DeepLOB & main & 48 & 0.303 & 19 & 9 \\
Submitted MMM-only & main & 12 & 0.480 & 1 & 5 \\
\bottomrule
\end{tabular}}
\end{table}

\begin{table}[h]
\caption{Submitted versus revised comparators (main assets, $B\in\{1,15\}$, mean Macro-F1 over 48 runs; the submitted
frozen mean uses 63 runs because some cells were duplicated).}
\label{tab:app-v3-hist}
\centering
\small
\appfitbox{%
\begin{tabular}{lrrrl}
\toprule
\textbf{Arm} & \textbf{Submitted} & \textbf{Revised (tuned)} & \textbf{Change} & \textbf{Collapsed: submitted $\rightarrow$ revised} \\
\midrule
Frozen MMM+AAF & 0.445 & 0.446 & $+0.001$ & 0 $\rightarrow$ 0 \\
Unfrozen / fine-tuned MMM+AAF & 0.414 & 0.452 & $+0.038$ & 5 $\rightarrow$ 0 \\
Random init / tuned scratch & 0.352 & 0.395 & $+0.043$ & 11 $\rightarrow$ 0 \\
DeepLOB & 0.303 & 0.390 & $+0.087$ & 19 $\rightarrow$ 4 \\
TABL & 0.390 & 0.387 & $-0.003$ & 2 $\rightarrow$ 2 \\
\bottomrule
\end{tabular}}
\end{table}

\paragraph{Largest submitted differences.} Table~\ref{tab:appendix-frozen-unfrozen-extremes} lists the submitted main-asset
configurations with the largest frozen-minus-fine-tuned differences in either direction, with whether each run collapsed
in the re-scoring. The submitted result tables and figures are superseded by Section~\ref{sec:results} and
Appendix~\ref{app:full-results} and are not repeated here.

\begin{table}[p]
\caption{Submitted protocol. Individual main-security configurations with the largest frozen-minus-unfrozen differences in either direction. Negative values indicate configurations in which full fine-tuning performs better. Added from the re-scoring: the largest share of predictions any one class receives, and whether the run collapsed (as defined in Table~\ref{tab:app-run-quality}). No frozen run in this table collapsed; in 7 of the 10 ``frozen helps most'' rows the unfrozen run did.}
\label{tab:appendix-frozen-unfrozen-extremes}
\centering
\appfitbox{%
\begin{tabular}{llrlrrrrl}
\toprule
\textbf{Subset} & \textbf{Task} & $\mathbf{B}$ & \textbf{Asset} & \textbf{Frozen} & \textbf{Unfrozen} & \textbf{$\Delta$} & \textbf{Frozen max share} & \textbf{Unfrozen collapsed (max share)} \\
\midrule
Unfrozen helps most & $\tau_{\mathrm{ofi}}$ & 15 & ASML & 0.422 & 0.483 & -0.061 & 0.67 & \textbf{yes} (0.91) \\
Unfrozen helps most & $\tau_{\mathrm{midprice}}$ & 8 & ASML & 0.559 & 0.606 & -0.048 & 0.71 & no (0.58) \\
Unfrozen helps most & $\tau_{\mathrm{ofi}}$ & 1 & ASML & 0.420 & 0.467 & -0.047 & 0.67 & no (0.82) \\
Unfrozen helps most & $\tau_{\mathrm{freq}}$ & 15 & ASML & 0.398 & 0.440 & -0.041 & 0.66 & no (0.67) \\
Unfrozen helps most & $\tau_{\mathrm{freq}}$ & 8 & AAPL & 0.388 & 0.427 & -0.039 & 0.61 & no (0.39) \\
Unfrozen helps most & $\tau_{\mathrm{cross}}$ & 1 & AMD & 0.302 & 0.339 & -0.037 & 0.67 & no (0.66) \\
Unfrozen helps most & $\tau_{\mathrm{freq}}$ & 8 & ASML & 0.404 & 0.438 & -0.034 & 0.80 & no (0.79) \\
Unfrozen helps most & $\tau_{\mathrm{midprice}}$ & 3 & ASML & 0.578 & 0.609 & -0.031 & 0.67 & no (0.62) \\
Unfrozen helps most & $\tau_{\mathrm{ofi}}$ & 1 & PLTR & 0.317 & 0.343 & -0.026 & 0.66 & no (0.49) \\
Unfrozen helps most & $\tau_{\mathrm{midprice}}$ & 1 & PLTR & 0.613 & 0.638 & -0.026 & 0.63 & no (0.59) \\
Frozen helps most & $\tau_{\mathrm{midprice}}$ & 8 & GOOG & 0.668 & 0.333 & 0.335 & 0.50 & \textbf{yes} (1.00) \\
Frozen helps most & $\tau_{\mathrm{freq}}$ & 8 & GOOG & 0.439 & 0.144 & 0.294 & 0.40 & \textbf{yes} (1.00) \\
Frozen helps most & $\tau_{\mathrm{freq}}$ & 15 & AMZN & 0.423 & 0.168 & 0.256 & 0.51 & \textbf{yes} (1.00) \\
Frozen helps most & $\tau_{\mathrm{freq}}$ & 15 & PLTR & 0.425 & 0.180 & 0.244 & 0.44 & \textbf{yes} (1.00) \\
Frozen helps most & $\tau_{\mathrm{cross}}$ & 15 & AAPL & 0.418 & 0.210 & 0.207 & 0.50 & \textbf{yes} (1.00) \\
Frozen helps most & $\tau_{\mathrm{ofi}}$ & 8 & PLTR & 0.356 & 0.176 & 0.180 & 0.45 & \textbf{yes} (1.00) \\
Frozen helps most & $\tau_{\mathrm{freq}}$ & 8 & PLTR & 0.438 & 0.263 & 0.176 & 0.41 & no (0.86) \\
Frozen helps most & $\tau_{\mathrm{cross}}$ & 8 & PLTR & 0.401 & 0.241 & 0.159 & 0.49 & \textbf{yes} (0.97) \\
Frozen helps most & $\tau_{\mathrm{cross}}$ & 8 & AAPL & 0.414 & 0.283 & 0.131 & 0.45 & no (0.86) \\
Frozen helps most & $\tau_{\mathrm{ofi}}$ & 15 & PLTR & 0.381 & 0.258 & 0.123 & 0.38 & no (0.77) \\
\bottomrule
\end{tabular}}
\end{table}

\FloatBarrier
\subsection{Compute}
\label{app:compute}

Every neural run used one GPU. The revision used \computeGPUh{} GPU-hours in total over \computeJobs{} GPU-job records, including
discarded and failed runs and short checks, of which 17.1 and
14.4 were the MMM-only and AAF-only pretraining runs and 237.4 the learning-rate sweeps. Large downstream grids included the frozen MMM+AAF grid
(138.0 GPU-hours), DeepLOB and TABL (122.2), the second downstream seed (80.5 at $B=1$\rev{, \computeSeedGPUh{} for $B=15$ and fine-tuning}), frozen MMM-only (71.6), held-out scratch
training (69.9), frozen AAF-only (69.4)\rev{, far transfer (\computeFarGPUh{}) and held-out fine-tuning (\computeHeldFtGPUh{})}. The first
sweep round took 172.1 GPU-hours for 192 runs (planned: 221), and the second edge extension 10.9 for 12 runs. A downstream
run of the comparator grid took 1.1--1.3 GPU-hours on average. The feature baselines ran as 48 CPU jobs\rev{, plus \computeFarCPUJobs{} for the far assets}.

\end{document}